\documentclass[letterpaper]{article} 
\usepackage{aaai2027}  
\usepackage[hyphens]{url}  
\usepackage{graphicx} 
\usepackage{natbib}  
\usepackage{caption} 
\usepackage{algorithm}
\usepackage{algorithmic}
\usepackage{amssymb}

\usepackage{amsfonts}
\usepackage{multirow}
\usepackage{amsmath}
\usepackage{colortbl}

\usepackage{newfloat}
\usepackage{listings}
\DeclareCaptionStyle{ruled}{labelfont=normalfont,labelsep=colon,strut=off} 
\floatstyle{ruled}
\newfloat{listing}{tb}{lst}{}
\floatname{listing}{Listing}

\usepackage{booktabs}

\title{Behavior-Aware Task-State Conditioning for Robust Cross-Session Neural Decoding}
\author{
    Yuqi Yang\textsuperscript{\rm 1},
    Tengjun Liu\textsuperscript{\rm 2},
    Yulong Peng\textsuperscript{\rm 1},
    Haiyan Zhang\textsuperscript{\rm 1},
    Ruixue Wang\textsuperscript{\rm 3},\\
    Shanshan Wang\textsuperscript{\rm 1},
    Zixin Huang\textsuperscript{\rm 1},
    Beining Shi\textsuperscript{\rm 1},
    Nenggan Zheng\textsuperscript{\rm 1},
    Shaomin Zhang\textsuperscript{\rm 1}\corresponding
}
\affiliations{
    \textsuperscript{\rm 1}Zhejiang University\qquad
    \textsuperscript{\rm 2}Brainsmart Technology Limited\qquad
    \textsuperscript{\rm 3}Westlake University\\
    shaomin@zju.edu.cn
}

\begin{document}

\maketitle

\begin{abstract}
Cross-session variation in neural recordings remains a major challenge for  reliable long-term motor decoding. 
For fully implantable brain-machine interfaces (iBMIs), such robustness must also be achieved under tight model size and computational budgets.
Existing approaches address cross-session variation primarily from the neural side, through cross-session alignment or multi-session pretraining. 
Yet closed-loop motor tasks provide a complementary source of information: task geometry and decoded trajectory history retain consistent physical meanings even when neural statistics drift across sessions.
We introduce the Behavior-Aware Task-State (BAT) Encoder, which organizes static task geometry and causal trajectory feedback into a compact trial-state representation while preserving task-space semantics.
We then formulate continuous motor decoding as task-state-conditioned inference and instantiate it in Neural BAT, a lightweight autoregressive spiking decoder that uses the BAT state as a query to condition neural evidence and recursively updates this state with predicted positions, enabling causal inference.
Neural BAT achieves the highest mean performance across all single-session benchmarks and leading held-out performance against alignment- and pretraining-based baselines with a favorable performance–parameter trade-off. 
As a transferable plug-in, the BAT Encoder improves held-out performance across all backbone--subject combinations and complements neural-data pretraining.
These results establish causal task-state conditioning as a complementary pathway toward accurate, robust, and parameter-efficient long-term closed-loop motor decoding.
\end{abstract}

\begin{links}
    \link{Code}{https://github.com/YangYangYangYuqi/NeuralBAT}
\end{links}

\section{Introduction}

Implantable brain--machine interfaces (iBMIs) decode neural activity to enable real-time control of robotic arms and computer cursors
\cite{rapeauxImplantableBrainMachine2021,flesherBraincomputerInterfaceThat2021,hochbergReachGraspPeople2012a,pandarinathHighPerformanceCommunication2017a}.
However, temporal nonstationarity in neural recordings causes substantial cross-session degradation in decoding accuracy, limiting the long-term reliability of motor iBMIs
\cite{schoonoverRepresentationalDriftPrimary2021,degenhartStabilizationBrainComputer2020}.
Long-term operation therefore requires causal decoders that remain accurate as neural observations change over time.
For fully implantable systems, this robustness must additionally be achieved under constrained model size and computational budgets
\cite{lorachWalkingNaturallySpinal2023a}.

Efforts to improve cross-session robustness in neural decoding have largely followed two neural-side routes. Alignment, domain adaptation, and channel-invariant representation learning explicitly reduce discrepancies across recordings
\cite{tanCRRLLearningChannelinvariant2025a,hongBidirectionalCrossdayAlignment2026},
whereas multi-session pretraining learns transferable neural representations from pooled recordings
\cite{yeNeuralDataTransformer2023,mentzelopoulosScalableCausalEnergy2025b,yangPretrainingReparametrizedSelfattention2025}.
Although these approaches differ in objectives and training strategies, they improve cross-session transfer primarily within the neural representation space.
We investigate a complementary source of robustness: using a causally evolving task state with stable physical semantics to condition the interpretation of session-varying neural evidence during continuous cross-session decoding.

Task-side information has been incorporated into iBMIs.
Target and cursor states have been used for intention estimation, movement relabeling, and decoder recalibration~\cite{giljaHighperformanceNeuralProsthesis2012a,wilsonLongtermUnsupervisedRecalibration2026}; environmental information has supported shared control after neural decoding~\cite{handelmanSharedControlBimanual2022,songRobotTrajectronV22025}; and session, subject, or task metadata has served as recording-level context for representation transfer~\cite{yeNeuralDataTransformer2023,azabouUnifiedScalableFramework2023c,yeGeneralistIntracorticalMotor2025b}. 
In these settings, task-side information primarily serves as supervision, recalibration cues, recording-level context, or post-decoding control. 
We focus on a less explored inference-time role: organizing task geometry and decoded trajectory history into a learned, compact, causally evolving within-trial state that directly conditions neural evidence at every step of continuous kinematic decoding.

This role is particularly relevant to cross-session decoding.
Neural activity recorded from a limited set of electrodes provides only a partial observation of a distributed motor-control process
\cite{kawaiMotorCortexRequired2015a,merelHierarchicalMotorControl2019,thuraBasalGangliaNot2017,popaCerebellumPredictionsErrors2019}, 
and its statistical distribution can change across sessions. 
In contrast, task-relevant objects, environmental constraints, and decoded trajectories retain consistent meanings within the task coordinate system.
We therefore ask whether a causally updated task state can serve as a stable semantic anchor for interpreting session-varying neural evidence.
Addressing this question requires a representation that causally captures static task geometry and dynamic behavioral feedback, and directly conditions continuous kinematic inference.
For fully implantable iBMIs, this task-state pathway must additionally remain compact enough to provide such conditioning without imposing substantial computational overhead.

We introduce the \emph{Behavior-Aware Task-State} (BAT) Encoder, a lightweight recurrent spiking encoder that compresses static task geometry and causal trajectory feedback into a compact trial state grounded in task space through a trial-map reconstruction objective. 
Building on BAT, we develop \textbf{Neural BAT}, a causal, autoregressive spiking neural network (SNN) that uses the BAT spike state as an attention query to aggregate neural evidence and recursively updates the trial state with predicted histories.
This coupled design supports causal streaming inference and sparse binary-spike communication, targeting cross-session robustness with a compact computational footprint aligned with implantable resource constraints.

Across four neural datasets and three motor tasks, Neural BAT achieves the highest performance across all single-session benchmarks and, in cross-session evaluations, delivers relative gains of 29.5--71.0\% in held-out $R^2$ over neural-only variants while exhibiting slower degradation.
Without explicit neural alignment or external neural-data pretraining, Neural BAT achieves leading held-out performance against alignment- and pretraining-based baselines.
Model-scale evaluations further confirm a favorable parameter--performance trade-off, supporting resource-efficient neural decoding.
Our main contributions are as follows:
\begin{enumerate}
    \item We formulate continuous motor decoding as task-state-conditioned inference and introduce the BAT Encoder, which causally updates a semantic anchor based on task geometry and the decoded trajectory through trial-map reconstruction.

    \item We develop Neural BAT, a causal SNN decoder that injects BAT-derived state as a feedback-conditioned query to aggregate neural evidence, improving cross-session robustness within a compact spike-driven architecture.

    \item We establish BAT as a transferable plug-in module that consistently improves held-out performance across four tested ANN and SNN decoding backbones.
\end{enumerate}

\section{Related Work}
\subsection{Task Context and Feedback for iBMIs}
Task goals and behavioral feedback have informed closed-loop iBMI systems.
Intention-estimation and recalibration methods, including ReFIT-KF, retrospective target inference, and PRI-T, use target locations, cursor states, or inferred selections to relabel intended movements and retrain decoders
\cite{giljaHighperformanceNeuralProsthesis2012a,willettComparisonIntentionEstimation2018,willettFeedbackControlPolicies2016,shanechiRobustBrainMachineInterface2016Nian4Yue1Ri,jarosiewiczVirtualTypingPeople2015,wilsonLongtermUnsupervisedRecalibration2026}.
Shared-autonomy methods incorporate environmental perception and robotic planning after neural decoding to modify control commands, avoid obstacles, or automate subtasks
\cite{handelmanSharedControlBimanual2022,songRobotTrajectronV22025}.
These methods primarily use task-side information for intention supervision, decoder recalibration, or downstream control. 
Neural BAT assigns it a different role: task geometry and decoded trajectory history form a causally evolving within-trial state that directly conditions continuous kinematic decoding.

\subsection{Cross-Session Neural Decoding}
Cross-session nonstationarity has motivated neural-side stabilization through representation alignment, domain adaptation, and latent-dynamics constraints.
Aligned FA, ADAN, and NoMAD map neural activity across sessions into stable reference spaces
\cite{degenhartStabilizationBrainComputer2020,farshchianAdversarialDomainAdaptation2019,maUsingAdversarialNetworks2023,karpowiczStabilizingBraincomputerInterfaces2025,pandarinathInferringSingletrialNeural2018},
whereas CRRL learns channel-invariant representations through channel reordering and missing-channel reconstruction
\cite{tanCRRLLearningChannelinvariant2025a}.
Multi-context models including NDT2, NDT3, and POYO aggregate recordings across sessions, subjects, and tasks to learn transferable neural representations and decoding mappings
\cite{yeNeuralDataTransformer2023,azabouUnifiedScalableFramework2023c,yeGeneralistIntracorticalMotor2025b,azabouMultisessionMultitaskNeural2025}.
These approaches improve robustness by aligning or transferring neural representations.
BAT operates on a complementary dimension, constructing a recursively updated task-side condition from task geometry and decoded trajectory history to provide stable semantic constraints for session-varying neural evidence.
This task-side mechanism complements both neural alignment and multi-context pretraining.

\subsection{Efficient Neural Decoding}
Resource-constrained implantable BMIs motivate compact models for continuous neural decoding
\cite{steinmetzNeuropixels20Miniaturized2021,lorachWalkingNaturallySpinal2023a}.
Lightweight recurrent architectures such as AEGRU reduce decoding cost through model compression
\cite{wangLeveragingRecurrentNeural2024a},
whereas SNN decoders exploit sparse spike representations and event-driven computation for low-latency continuous motor decoding
\cite{liuMotorSRNNSpikingRecurrent2025,liuDecodingFingerVelocity2024a,yikNeurobenchFrameworkBenchmarking2025,taeckensSpikingNeuralNetwork2024,liaoEnergyEfficientSpikingNeural2022a,zhouGrandChallengeNeural2024}.
Spikachu and RAT SNN further demonstrate causal decoding and cross-context pretraining while maintaining relatively low model complexity
\cite{mentzelopoulosScalableCausalEnergy2025b,yangPretrainingReparametrizedSelfattention2025}.
Neural BAT extends efficient spiking decoding by introducing a compact task-state pathway, transforming neural-only spiking attention into feedback-conditioned evidence aggregation.
This design keeps task-state conditioning lightweight while achieving a favorable trade-off between cross-session robustness and model efficiency.

\section{Method}
\subsection{Task-State-Conditioned Autoregressive Decoding}

Let $\mathbf x_{1:t}$ denote the neural observations up to time $t$, $\mathbf y_t$ the kinematic target, and $\hat{\mathbf y}_t$ its prediction.
A neural-only causal decoder takes the neural history as its sole input:
\begin{equation}
\hat{\mathbf y}_t
=
f_{\theta}(\mathbf x_{1:t}).
\end{equation}

In closed-loop iBMIs, task context and previous kinematic estimates are also causally available.
We summarize this information in a task state $\mathbf z_t$ and formulate continuous motor decoding as task-state-conditioned inference:
\begin{align}
\mathbf{d}_{t}^{\mathrm{dyn}} &= G(\widetilde{\mathbf{y}}_{<t}), \\
\mathbf{z}_{t} &= E_{\phi}(\mathbf{d}_{t}^{\mathrm{st}}, \mathbf{d}_{t}^{\mathrm{dyn}}, \mathbf{z}_{t-1}), \\
\hat{\mathbf{y}}_{t} &= f_{\theta}(\mathbf{x}_{1:t}, \mathbf{z}_{t}).
\end{align}
Here, $\mathbf d_t^{\mathrm{st}}$ encodes the task geometry and spatial constraints, while $\mathbf d_t^{\mathrm{dyn}}$ is constructed by $G(\cdot)$ from the kinematic history $\widetilde{\mathbf y}_{<t}$ available to the feedback pathway.
The state updater $E_{\phi}$ recursively integrates both sources with the latent trial-state representation $\mathbf z_{t-1}$.
The following subsection instantiates this formulation with the BAT Encoder.

Under squared loss, the predictive opportunity can be expressed exactly.
Let $\mathbf X_t$, $\mathbf Z_t$, and $\mathbf Y_t$ denote the random variables corresponding to neural history, causal task state, and
kinematic target.
If $\mathcal R_{\mathbf X}^{\star}$ and $\mathcal R_{\mathbf X,\mathbf Z}^{\star}$ are the minimum expected squared errors conditioned on $\mathbf X_t$ and $(\mathbf X_t,\mathbf Z_t)$:
\begin{align}
\mathcal R_{\mathbf X}^{\star}
-
\mathcal R_{\mathbf X,\mathbf Z}^{\star}
=
\mathbb E
\left[
\left\|
\mathbb E[\mathbf Y_t\mid\mathbf X_t,\mathbf Z_t]
-
\mathbb E[\mathbf Y_t\mid\mathbf X_t]
\right\|_2^2
\right].
\end{align}
The gain is strictly positive whenever conditioning on the task state changes the conditional mean of the kinematics, resolving ambiguities left by neural history alone.
Moreover, because task geometry and trajectory coordinates retain consistent behavioral meanings across sessions, the resulting state provides a session-consistent semantic anchor for interpreting session-dependent neural evidence.
The BAT Encoder described next realizes this causal state efficiently.

\begin{figure}[t]
\centering
\includegraphics[width=0.8\columnwidth]{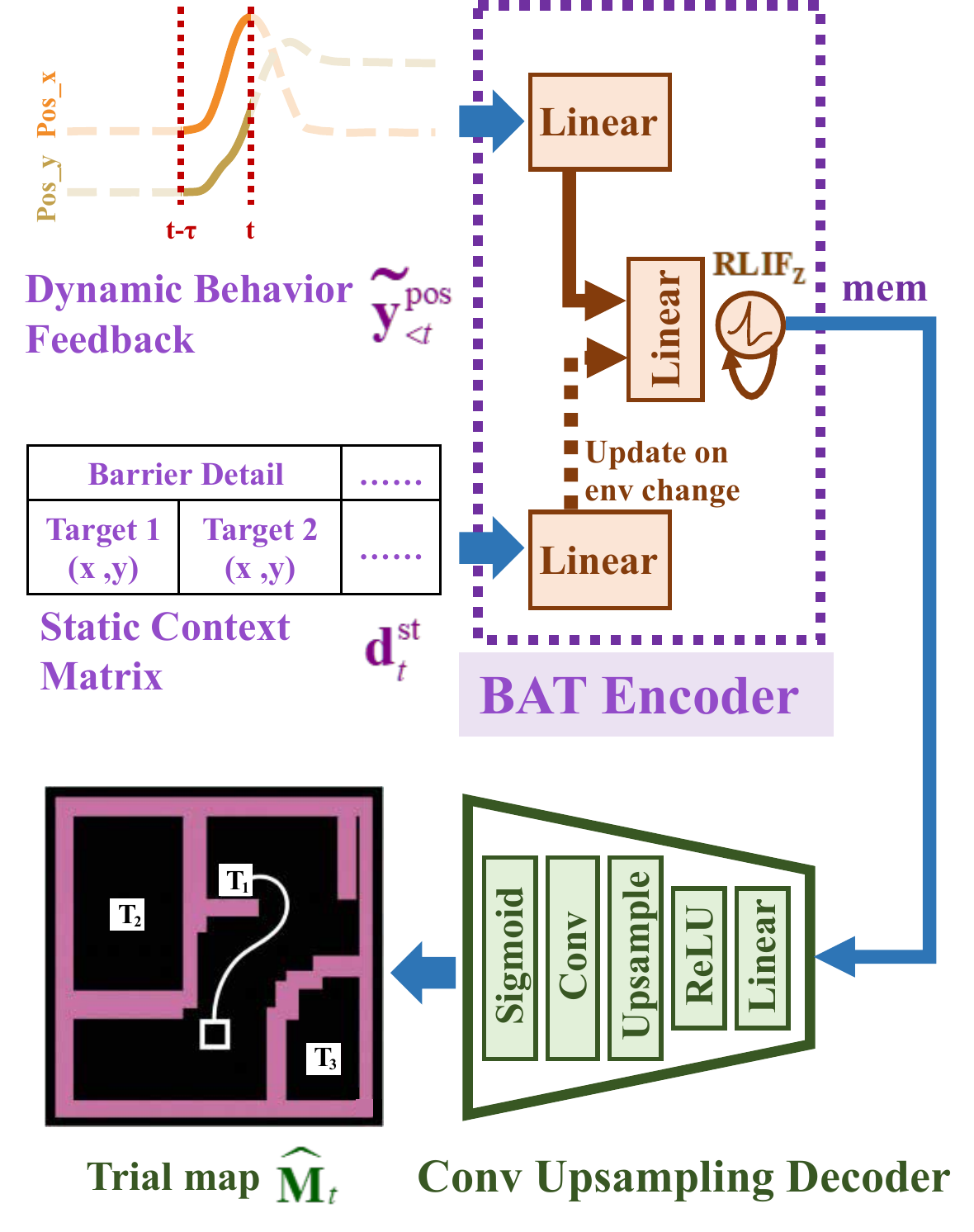}
\caption{BAT Encoder.
The environmental description and position feedback are processed through an RLIF layer to produce spike and membrane-potential states, with the static branch updated only when the environment description changes.
The membrane-potential state is used to reconstruct the trial map, thereby endowing the compact representation with explicit task-space semantics.}
\label{fig:bat_encoder}
\end{figure}

\subsection{Lightweight Factorized Trial-State Representation}

To preserve the spatial semantics of dense task-space maps, we design the BAT Encoder to factorize the causal task state into piecewise-static task geometry and dynamically updated position feedback and to compress both components into a compact trial-state representation (Fig.~\ref{fig:bat_encoder}).
In the controlled iBMI tasks studied here, these causal variables are supplied by the experimental system.
The same encoder interface can also accept task-state estimates produced by an upstream state-estimation module in more complex environments.

We factorize the input into a piecewise-static environmental description and step-updated dynamic feedback:
\begin{align}
\label{eq:bat_input}
\mathbf d_t^{\mathrm{dyn}}
&=
G\left(
\widetilde{\mathbf y}_{<t}
\right)
=
\widetilde{\mathbf y}_{t-\tau:t-1}^{\mathrm{pos}}. \\
\mathbf h_t^{\mathrm{st}}
&=
\begin{cases}
W_{\mathrm{st}}\mathbf d_t^{\mathrm{st}},
& \Delta_t^{\mathrm{env}}=1,\\
\mathbf h_{t-1}^{\mathrm{st}},
& \Delta_t^{\mathrm{env}}=0,
\end{cases}\\
\mathbf h_t^{\mathrm{dyn}}
&=
W_{\mathrm{dyn}}\mathbf d_t^{\mathrm{dyn}}.
\end{align}
Here, $\tau$ is the length of the recent position buffer, and $W_{\mathrm{st}}$ and $W_{\mathrm{dyn}}$ are learned linear projections.
The indicator $\Delta_t^{\mathrm{env}}$ specifies whether the current environment configuration has changed.
The static component is recomputed only when the task state changes, thereby reducing redundant computation.

The two representations are fused and passed through a recurrent leaky integrate-and-fire (RLIF) state updater:
\begin{align}
\left(
\mathbf z_t^{\mathrm{spk}},
\mathbf z_t^{\mathrm{mem}}
\right)
=
\operatorname{RLIF}
\left(
W_{\mathrm{fus}}
\left[
\mathbf h_t^{\mathrm{st}};
\mathbf h_t^{\mathrm{dyn}}
\right]
\right).
\end{align}
The fusion mapping $W_{\mathrm{fus}}$ can be folded into $W_{\mathrm{st}}$ and $W_{\mathrm{dyn}}$ at inference time.
This produces a deployment structure equivalent to the training-time model while reducing parameter access, memory traffic, and computation without changing its outputs.
The membrane-potential state $\mathbf z_t^{\mathrm{mem}}$ provides semantic supervision during pretraining, whereas the event-driven spike state $\mathbf z_t^{\mathrm{spk}}$ is used for neural decoding.

To preserve explicit task-space semantics in the compact trial-state representation, we construct a trial map $\mathbf M_t$: the environmental geometry and task-cue channels are rasterized from $\mathbf d_t^{\mathrm{st}}$, while the motion channel is derived from $\widetilde{\mathbf y}_{<t}^{\mathrm{pos}}$.
\begin{align}
\mathbf M_t
=
\mathcal R
\left(
\mathbf d_t^{\mathrm{st}},
\widetilde{\mathbf y}_{<t}^{\mathrm{pos}}
\right),
\end{align}
where $\mathcal R$ is a fixed, non-learnable rasterization operator.
For example, in the MAZE task, these channels encode the obstacle layout, candidate targets, and cursor trajectory.

A convolutional upsampling decoder reconstructs the task-space feedback map $\mathbf M_t$ from $\mathbf z_t^{\mathrm{mem}}$ (Fig.~\ref{fig:bat_encoder}):
\begin{align}
\widehat{\mathbf M}_t
=
D_{\psi}
\left(
\mathbf z_t^{\mathrm{mem}}
\right).
\end{align}
Although the BAT Encoder receives only the most recent $\tau$ position states at $t$ (Eq.~\eqref{eq:bat_input}), the motion channel of the reconstruction target contains the complete trajectory up to $t-1$.
This auxiliary objective therefore encourages the recurrent state to accumulate trial information over a longer temporal horizon.
The map decoder $D_{\psi}$ is removed after pretraining and does not participate in subsequent neural decoding.

Task-relevant spatial cues and movement trajectories typically occupy only a small fraction of the map. To prevent ignoring these sparse semantics, we introduce a channel-weighted curriculum Gaussian-diffusion mean squared error (MSE) reconstruction loss:

\begin{align}
\mathcal L_{\mathrm{recon}}
=
\frac{1}{T}
\sum_{t=1}^{T}
\sum_{c\in\mathcal C}
w_c\,
\operatorname{MSE}
\left(
\widehat{\mathbf M}_t^{(c)},
\mathcal B_c^{(e)}
\left(
\mathbf M_t^{(c)}
\right)
\right),
\end{align}
\begin{align}
\mathcal B_c^{(e)}
=
\begin{cases}
\mathcal I,
& c=\mathrm{env},\\
\mathcal G_{k_c(e),\sigma_c(e)}\ast(\cdot),
& c\in\{\mathrm{task},\mathrm{motion}\},
\end{cases}
\end{align}
where $\mathcal C=\{\mathrm{env},\mathrm{task},\mathrm{motion}\}$ denotes the three map channels.
The Gaussian-diffusion operator is denoted by $\mathcal G_{k_c(e),\sigma_c(e)}$, whose kernel size $k_c(e)$ and standard deviation $\sigma_c(e)$ are cosine-annealed over training epochs.
$\mathcal I$ denotes the identity mapping and $w_c$ denotes the channel weight.

\begin{figure}[t]
\centering
\includegraphics[width=0.9\columnwidth]{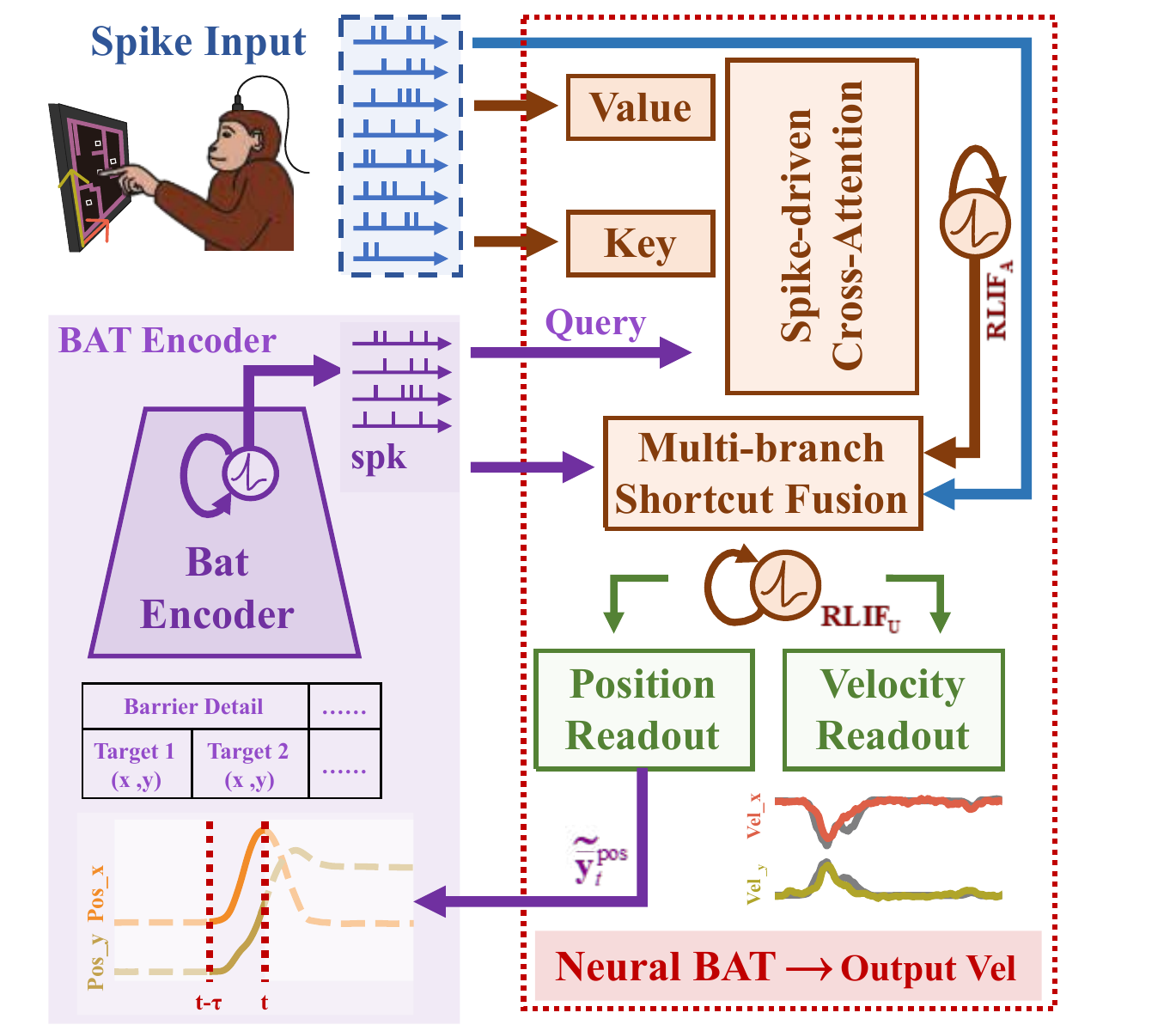}
\caption{Neural BAT Spiking Decoder.
Neural spikes generate the keys and values, while the trial-state representation produced by the BAT Encoder serves as the query.
Time-step-wise spiking cross-attention uses this query to conditionally aggregate neural evidence.
Parallel readouts predict velocity and position from the fused representation, and the position prediction updates subsequent dynamic feedback.}
\label{fig:neural_bat_decoder}
\end{figure}

\subsection{Feedback-Conditioned Spiking Decoder}

Neural BAT combines the BAT Encoder with the efficient spiking-attention backbone of RAT SNN for causal decoding
\cite{yangPretrainingReparametrizedSelfattention2025}.
The key and value branches remain neural, while the query is derived from the BAT Encoder (Fig.~\ref{fig:neural_bat_decoder}).
This asymmetric design transforms neural-only attention into feedback-conditioned cross-attention: task geometry and decoded trajectory history determine how the current neural evidence is aggregated at each time step.

Formally, Neural BAT performs feedback-conditioned decoding through time-step-wise cross-attention:
\begin{align}
\mathbf S_t^{\mathrm{spk}}
&=
\operatorname{LIF}_{S}
\left(
\mathcal P_{S}(\mathbf x_t)
\right),
\quad S\in\{K,V\},\\
\mathbf Q_t^{\mathrm{spk}}
&=
\mathbf z_t^{\mathrm{spk}}.
\end{align}
Here, $\mathcal P_S(\cdot)$ denotes a reparameterizable neural projection, and $\mathbf x_t\in\mathbb R^{C}$ denotes the cortical spike vector at time $t$.
The BAT output and neural projections are organized into the same multi-head representation, giving
$\mathbf Q_t^{\mathrm{spk}},
\mathbf K_t^{\mathrm{spk}},
\mathbf V_t^{\mathrm{spk}}
\in\mathbb R^{N\times d}$
for each head, where $N$ is the number of latent tokens and $d$ is the per-head feature dimension.
We omit the head index for clarity.
Following spike-driven linear attention
\cite{yaoSpikedrivenTransformer2023a,yaoSpikedrivenTransformerV22023},
matrix associativity gives
\begin{align}
\mathbf A_t^{\mathrm{spk}}
&=
\operatorname{RLIF}
\left(
(\mathbf Q_t^{\mathrm{spk}}
\mathbf K_t^{\mathrm{spk}\top})
\mathbf V_t^{\mathrm{spk}}
\right)\\
&=
\operatorname{RLIF}
\left(
\mathbf Q_t^{\mathrm{spk}}
(\mathbf K_t^{\mathrm{spk}\top}
\mathbf V_t^{\mathrm{spk}})
\right).
\end{align}
With $d<N$ in our configuration, this reordering reduces the attention complexity from $O(N^2d)$ to $O(Nd^2)$.

To preserve direct neural and task-state information alongside their cross-attention interaction, we fuse three projected branches: the attention output, neural observation, and BAT query.
The resulting feedback-conditioned representation is
\begin{align}
\mathbf U_t^{\mathrm{spk}}
=
\operatorname{RLIF}_{U}
\left(
\mathcal P_A(\mathbf A_t^{\mathrm{spk}})
+
\mathcal P_X(\mathbf x_t)
+
\mathcal P_Q(\mathbf Q_t^{\mathrm{spk}})
\right),
\end{align}
where $\mathcal P_A$, $\mathcal P_X$, and $\mathcal P_Q$ are dimension-matched reparameterizable projections.
This fusion retains modality-specific evidence while allowing the attention branch to capture their task-conditioned interaction.

Neural BAT uses parallel position and velocity readout heads to predict cursor position and velocity simultaneously:
\begin{equation}
\begin{aligned}
\hat{\mathbf y}_t^{\mathrm{vel}}
=
R_{\mathrm{vel}}
\bigl(
\mathbf U_t^{\mathrm{spk}}
\bigr)
&,
\qquad
\hat{\mathbf y}_t^{\mathrm{pos}}
=
R_{\mathrm{pos}}
\bigl(
\mathbf U_t^{\mathrm{spk}}
\bigr), \\[4pt]
R_r(\mathbf U)
&=
\operatorname{LI}_r
\bigl(
W_r\mathbf U
\bigr),
\end{aligned}
\end{equation}
where $\operatorname{LI}_r$ denotes the leaky-integrator (LI) readout dynamics. The position head serves a dual role.
First, position provides a slowly varying spatial target that complements the instantaneous velocity supervision used for control.
Second, its prediction supplies the feedback signal that updates the BAT state.
During autoregressive inference, $\hat{\mathbf y}_t^{\mathrm{pos}}$ is appended to the position history to construct $\mathbf d_{t+1}^{\mathrm{dyn}}$, after which the BAT Encoder updates $\mathbf z_{t+1}$.
The prediction at time $t+1$ therefore depends only on the current neural observation, causally available task geometry, previous model predictions, and recurrent states, forming a closed-loop decoding process.

\subsection{Training and Causal Inference}
Neural BAT is trained in two stages that assign distinct roles to task-state learning and neural decoding.
The first stage learns an explicitly spatial BAT representation from task-side reconstruction alone, and the second stage learns the neural-to-kinematic mapping while keeping this semantic state space fixed.
This separation makes the BAT Encoder reusable across sessions and decoding backbones that share a compatible task-state description.

\textbf{BAT Encoder pretraining.}
We independently optimize the BAT Encoder $E_\phi$ and map decoder $D_\psi$ using the trial-map reconstruction objective defined above:
\begin{align}
(\phi^\star,\psi^\star)
=
\arg\min_{\phi,\psi}
\mathcal L_{\mathrm{recon}}.
\end{align}
After pretraining, the map decoder $D_\psi$ is removed and only the BAT Encoder $E_{\phi^\star}$ is retained.
Its parameters are frozen during subsequent neural-decoder training so that the trial-state representation preserves the task-space semantics acquired during pretraining.

\textbf{Neural BAT decoder training.}
We freeze the BAT Encoder and train the Neural BAT backbone and parallel readouts using a joint position--velocity prediction loss $\mathcal L_{\mathrm{pred}}$:
\begin{equation}
\mathcal{L}_{\mathrm{pred}}
=
\frac{1}{T}
\sum_{t=1}^{T}
\left(
\left\|
\hat{\mathbf y}_t^{\mathrm{vel}}
-
\mathbf y_t^{\mathrm{vel}}
\right\|_2^2
+
\lambda
\left\|
\hat{\mathbf y}_t^{\mathrm{pos}}
-
\mathbf y_t^{\mathrm{pos}}
\right\|_2^2
\right).
\end{equation}

We use scheduled sampling to bridge feedback distributions encountered during training and inference.
At each time step of epoch $e$, we sample
$b_{t,e}\sim\operatorname{Bernoulli}(p_e)$ and set
\begin{align}
\widetilde{\mathbf y}_{t-1}^{\mathrm{pos}}
=
b_{t,e}\mathbf y_{t-1}^{\mathrm{pos}}
+
(1-b_{t,e})
\operatorname{sg}
\left(
\hat{\mathbf y}_{t-1}^{\mathrm{pos}}
\right).
\end{align}
Here, $b_{t,e}=1$ selects ground truth and $b_{t,e}=0$ the previous prediction.
The teacher-forcing probability $p_e$ is cosine-annealed to zero, and $\operatorname{sg}(\cdot)$ stops gradients through the sampled prediction.
At inference, teacher forcing is disabled completely: every output depends only on neural observations available up to the current time, causally available task state, previous predictions, and recurrent states, with no access to future kinematics or ground-truth positions.

Before deployment, the reparameterizable projection branches used during training are folded into equivalent single-path mappings.
Except for the lightweight structured-state projections, the neural-decoding backbone communicates through binary spikes between spiking layers, preserving spike-driven sparse-AC computation.

\begin{table*}[t!]
\centering
\footnotesize
\begin{tabular}{l l c c c c c}
\hline
Method & Model & Pretrained & Monkey I & Monkey L & MC\_MAZE & MC\_RTT \\
\hline
\multirow{2}{*}{ANN}
& GRU~\citep{wangLeveragingRecurrentNeural2024a}
& $\times$
& 71.00$\pm$0.69
& 62.33$\pm$0.92
& 79.60$\pm$0.50
& 59.20$\pm$2.30 \\

& AEGRU~\citep{wangLeveragingRecurrentNeural2024a}
& $\times$
& 73.00$\pm$0.53
& 66.80$\pm$0.64
& 74.99$\pm$0.20
& 42.70$\pm$0.20 \\
\hline

\multirow{4}{*}{SNN}
& Spikachu~\citep{mentzelopoulosScalableCausalEnergy2025b}
& $\checkmark$
& 63.90$\pm$0.73
& 57.31$\pm$0.11
& 78
& 56 \\

& bigRSNN~\citep{liuDecodingFingerVelocity2024a}
& $\checkmark$
& 70.89$\pm$0.45
& 68.70$\pm$0.36
& 90.38$\pm$0.06
& 78.55$\pm$0.19 \\

& RAT SNN~\citep{yangPretrainingReparametrizedSelfattention2025}
& $\checkmark$
& \underline{74.06$\pm$0.42}
& \underline{70.40$\pm$0.68}
& \underline{91.16$\pm$0.19}
& \underline{78.70$\pm$0.66} \\

& Neural BAT
& $\times$
& \textbf{80.25$\pm$0.31}
& \textbf{72.67$\pm$0.72}
& \textbf{91.20$\pm$0.21}
& \textbf{84.57$\pm$0.54} \\
\hline
\end{tabular}
\caption{Single-session velocity decoding $R^2\times100$ across NHP and
NLB datasets. ``Pretrained'' indicates multi-session pretraining
before fine-tuning. Reproduced results are reported as
mean$\pm$s.d.; best in \textbf{bold} and second-best
\underline{underlined}.}
\label{tab:all_results}
\end{table*}

\begin{table*}[t]
\centering

{\footnotesize
\setlength{\tabcolsep}{2.5pt}
\begin{tabular}{@{}l c c c c c c c@{}}
\toprule
\multirow{2}{*}{Model}
& \multicolumn{4}{c}{Monkey C: Days since day 0}
& \multicolumn{3}{c}{Monkey M: Days since day 0} \\
\cmidrule(lr){2-5}\cmidrule(lr){6-8}
& 0
& $[5,10)$
& $[10,20)$
& $[20,40)$
& 0
& $[10,20)$
& $[20,40)$ \\
\midrule

\multicolumn{8}{@{}l}{\textit{Classical}} \\
Aligned FA~\citep{degenhartStabilizationBrainComputer2020}
& 84
& 59
& 52
& 45
& 68
& 38
& 34 \\

\midrule

\multicolumn{8}{@{}l}{\textit{ANN}} \\
CRRL$^\ddagger$~\citep{tanCRRLLearningChannelinvariant2025a}
& 84
& 75
& \underline{68}
& \textbf{65}
& 68
& 51
& 45 \\

NoMAD$^\ddagger$~\citep{karpowiczStabilizingBraincomputerInterfaces2025}
& 66.16$\pm$1.97
& 45.91$\pm$0.65
& 46.13$\pm$2.18
& 19.23$\pm$2.25
& 76.97$\pm$1.04
& 56.24$\pm$2.93
& 50.24$\pm$4.34 \\

AEGRU~\citep{wangLeveragingRecurrentNeural2024a}
& 83.54$\pm$1.19
& 66.28$\pm$3.14
& 38.77$\pm$2.61
& 33.29$\pm$5.67
& 81.46$\pm$0.45
& 37.70$\pm$2.22
& 27.22$\pm$2.55 \\

\rowcolor{black!5}
\quad +BAT
& 84.18$\pm$0.72
& 66.75$\pm$1.23
& 43.47$\pm$2.11
& 40.71$\pm$2.87
& 82.41$\pm$0.71
& 51.22$\pm$0.24
& \underline{50.98$\pm$2.03} \\

\midrule

\multicolumn{8}{@{}l}{\textit{SNN}} \\
Spikachu~\citep{mentzelopoulosScalableCausalEnergy2025b}
& 79.89$\pm$3.51
& 35.11$\pm$4.14
& 26.98$\pm$10.31
& 36.15$\pm$8.87
& 51.95$\pm$4.49
& 48.13$\pm$5.25
& 21.22$\pm$8.95 \\

\rowcolor{black!5}
\quad +BAT
& 85.49$\pm$0.72
& 55.94$\pm$3.90
& 31.99$\pm$14.76
& 36.53$\pm$10.10
& 59.28$\pm$2.24
& 46.62$\pm$4.39
& 23.30$\pm$7.65 \\

\addlinespace[1pt]

bigRSNN~\citep{liuDecodingFingerVelocity2024a}
& 89.23$\pm$0.64
& 70.01$\pm$1.77
& 55.64$\pm$3.99
& 25.11$\pm$5.17
& 82.78$\pm$0.87
& 64.87$\pm$1.03
& 22.29$\pm$3.56 \\

\rowcolor{black!5}
\quad +BAT
& 89.42$\pm$0.61
& 72.66$\pm$1.46
& 59.48$\pm$3.98
& 34.50$\pm$3.86
& 83.02$\pm$0.92
& \underline{69.48$\pm$0.84}
& 31.54$\pm$3.34 \\

\addlinespace[1pt]

RAT SNN$^*$~\citep{yangPretrainingReparametrizedSelfattention2025}
& \underline{92.69$\pm$0.11}
& 73.13$\pm$2.14
& 59.63$\pm$1.34
& 29.62$\pm$1.06
& \underline{83.37$\pm$0.06}
& 65.76$\pm$1.00
& 32.97$\pm$1.50 \\

\rowcolor{black!5}
\quad +BAT$^*$
& \textbf{93.33$\pm$0.16}
& \underline{79.11$\pm$2.64}
& 65.31$\pm$2.10
& 43.58$\pm$3.36
& \textbf{84.55$\pm$0.40}
& \textbf{74.09$\pm$1.38}
& 47.95$\pm$1.40 \\

\addlinespace[1pt]

\rowcolor{black!5}
\quad \textbf{Neural BAT}
& 92.39$\pm$0.24
& \textbf{83.12$\pm$2.19}
& \textbf{68.10$\pm$0.22}
& \underline{58.95$\pm$3.03}
& 82.46$\pm$2.58
& 65.28$\pm$5.80
& \textbf{55.64$\pm$2.78} \\

\bottomrule
\end{tabular}
}

\caption{Cross-session velocity decoding ($R^2\times100$) on Monkeys C and M, grouped by
days since each subject's initial recording (day 0). Entries with error estimates report
the mean$\pm$s.d. over four seeds. Models are grouped
into classical, ANN, and SNN families. Aligned FA and CRRL share the
same Wiener filter decoder on day 0. $^\ddagger$ denotes noncausal
decoding, and $^*$ denotes external neural-data pretraining. Shaded rows
denote BAT-based variants.}
\label{tab:temporal_robustness_chewie_mihili}
\end{table*}

\section{Experiments}
\subsection{Datasets and experiment setup}
We evaluate Neural BAT on four neural datasets spanning six non-human primates and three forelimb motor tasks: Center-out (CO), random target task (RTT), and MAZE~\cite{maUsingAdversarialNetworks2023,odohertyNonhumanPrimateReaching2017,dyerCryptographybasedApproachMovement2017,peiNeuralLatentsBenchmark2021}. 
For single-session evaluation, the BAT Encoder and Neural BAT are trained exclusively on the training split of the target session.
For cross-session evaluation, sessions are partitioned into held-in and held-out sets by elapsed days from a reference recording, with all training restricted to held-in training splits.
We quantify robustness by mean held-out performance and its temporal slope across recording days.

We compare against representative iBMI decoders, including ANN/SNN models, cross-session alignment methods, and pretrained models.
We report published results when the data split, prediction target, and evaluation protocol are consistent with ours; otherwise, we reproduce publicly available implementations under the unified NeuroBench evaluation protocol~\cite{yikNeurobenchFrameworkBenchmarking2025}.
Detailed dataset descriptions, preprocessing procedures, implementation details, and baseline configurations are provided in the supplementary material.

\subsection{Neural BAT Enhances Single-Session Decoding}
We evaluate Neural BAT on four single-session benchmarks covering three forelimb motor tasks: MAZE, RTT, and CO (Table~\ref{tab:all_results}).
Cross-session pretrained baselines first learn neural representations from multiple sessions of the same subject and subsequently fine-tune on the target session, whereas Neural BAT is trained solely on the target-session training split.
Neural BAT achieves state-of-the-art performance across all benchmarks, including MC\_MAZE, where the competitive baselines already exceed $R^2\times100=90$, demonstrating that the task state and recent motor feedback encoded by BAT effectively condition instantaneous neural evidence.

\begin{figure}[t!]
\centering
\includegraphics[width=0.87\columnwidth]{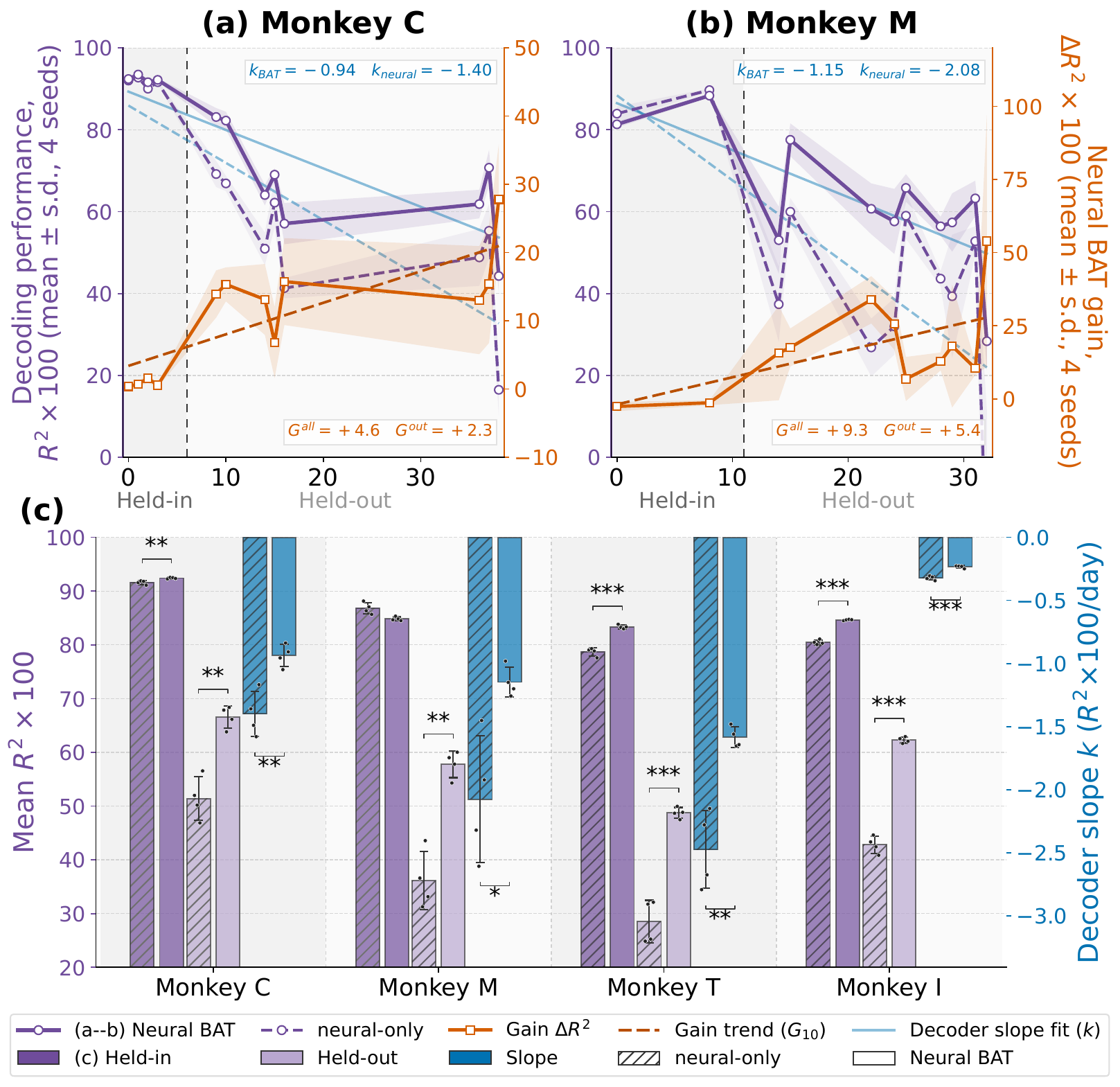}
\caption{BAT improves cross-session decoding.
(a--b) Session-wise velocity $R^2\times100$ on Monkeys C and M (mean$\pm$s.d., four seeds) for Neural BAT (solid blue), its matched
neural-only control (dashed blue), and their paired gain (orange).
Vertical lines separate held-in and held-out sessions; annotations show the decoder slope $k$ and gain slopes per 10 days over all
($G^{\mathrm{all}}$) and held-out ($G^{\mathrm{out}}$) sessions.
(c) Seed-wise held-in/held-out means and all-session slopes.
Asterisks denote one-sided paired $t$-tests ($*p<0.05$, $**p<0.01$, $***p<0.001$).
Results for Monkeys T and I are provided in the supplementary material.}
\label{fig:neural_bat_cross_session}
\end{figure}

\begin{table}[t!]
\centering
\footnotesize
\setlength{\tabcolsep}{3.2pt}
\begin{tabular}{@{}l c c c@{}}
\toprule
Variant & Inputs & Held-in & Held-out \\
\midrule
Neural-only
& N
& 91.60$\pm$0.36
& 51.40$\pm$4.04 \\

Neural + dynamic
& N+D
& 92.19$\pm$0.20
& 48.56$\pm$7.45 \\

Neural + static
& N+S
& 91.58$\pm$0.34
& 61.94$\pm$3.13 \\

Neural BAT
& N+S+D
& \textbf{92.42$\pm$0.14}
& \textbf{66.55$\pm$2.06} \\
\midrule
Task-state only
& S+D
& 19.20$\pm$9.77
& 19.08$\pm$9.39 \\
\bottomrule
\end{tabular}
\caption{Neural and task-state input ablation on Monkey C.
Values are $R^2\times100$ (four seeds).
N, S, and D denote neural activity, static task geometry, and causally
accumulated decoded-trajectory feedback; \textbf{bold} marks the best mean.}
\label{tab:trial_state_ablation}
\end{table}

\subsection{Neural BAT Enhances Cross-Session Robustness}
Cross-day representational drift is a major source of degradation in neural decoding performance~\cite{schoonoverRepresentationalDriftPrimary2021}. 
\begin{table}[t!]
\centering
\footnotesize
\renewcommand{\arraystretch}{1.1}
\setlength{\tabcolsep}{4pt}
\begin{tabular}{lcc}
\hline
Model & \multicolumn{2}{c}{Synaptic Operations} \\
\cline{2-3}
 & Effective MACs & Effective ACs \\
\hline
AEGRU & 25,095$\pm$69 & 0 \\
bigRSNN & 0 & 42,003$\pm$6,281 \\
RAT SNN & 0 & 65,307$\pm$841 \\
Spikachu & 4,027,986$\pm$56,810 & 470,989$\pm$12,957 \\
\hline
Neural BAT (227k) & 1,533 & 22,182$\pm$1,260 \\
\hline
\end{tabular}
\caption{Effective synaptic operations per time step.}
\label{tab:synaptic_operations}
\end{table}

For Monkeys C and M, we train on held-in CO sessions and evaluate directly on held-out sessions (Table~\ref{tab:temporal_robustness_chewie_mihili}). The supplement details the splits.
Neural BAT performs causal decoding and achieves the highest mean $R^2$ across three of five held-out day intervals. 
It even outperforms noncausal alignment methods, models pretrained on external neural data, and models incorporating cross-session alignment.
These results demonstrate robust cross-session decoding without session-specific recalibration.

To isolate task-state conditioning, we compare Neural BAT with a matched neural-only control that replaces the BAT-derived trial state with a neural-derived query while retaining the same backbone and training protocol. 
Across all four subjects and two forelimb motor tasks, CO and RTT, Neural BAT significantly improves mean held-out performance in all four subjects with a flatter all-session decoding trend. 
Correspondingly, the paired-gain slope is positive for all four subjects when estimated across all sessions ($G^{\mathrm{all}}>0$) and for three subjects when estimated only on held-out sessions ($G^{\mathrm{out}}>0$). These results demonstrate slower cross-session performance degradation and a relative advantage that generally increases with session interval.
Notably, Monkey T alternates between RTT and CO sessions, introducing both temporal and task-condition changes. 
Nevertheless, the BAT-induced improvements in performance and slope persist, demonstrating enhanced decoding robustness under changes in recording time and task context.

\subsection{Ablation of Trial-State Components}
We ablate neural activity and the two components of the BAT state---static task geometry and dynamic decoded-trajectory feedback (Table~\ref{tab:trial_state_ablation}).
The Neural + static and Neural + dynamic variants retain the neural backbone but receive only the indicated task-state component, whereas the task-state-only control removes neural input.
Neural BAT achieves the highest mean held-in and held-out performance.
Static task geometry provides the primary held-out gain, raising performance from 51.40 to 61.94, while adding dynamic feedback further improves it to 66.55.
The task-state-only control has similar held-in and held-out means (19.20 versus 19.08) but is insufficient for accurate decoding alone.
Together, these results identify BAT as a session-stable condition that complements, rather than replaces, neural evidence.
Additional ablations of trial-map encoding, training strategy, and conditioning paths are provided in the supplementary material.

\subsection{Parameter-Efficient Scaling of Neural BAT}
\begin{figure}[t!]
\centering
\includegraphics[width=0.95\columnwidth]{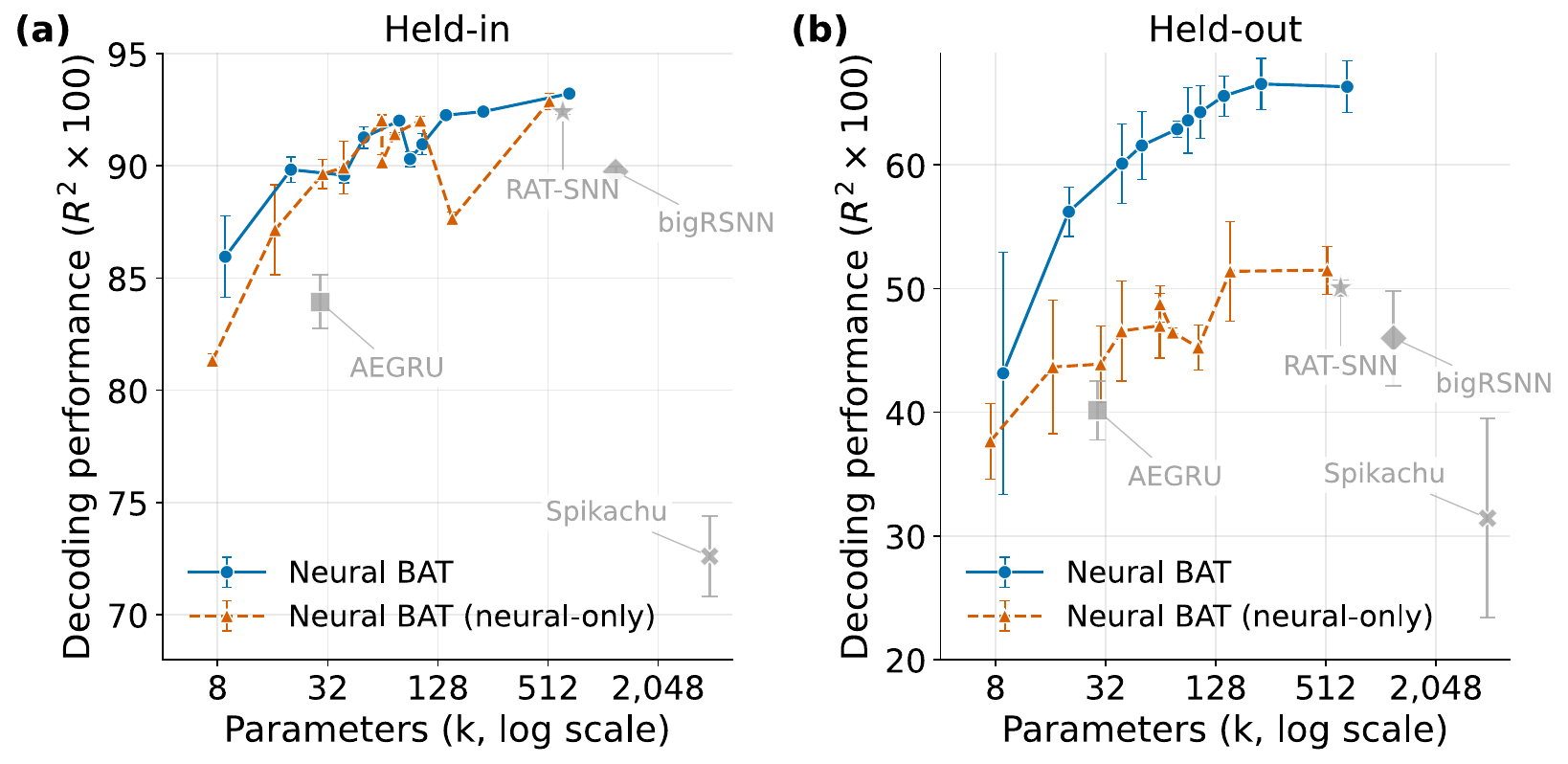}
\caption{Parameter--performance trade-off on Monkey C.
Held-in (a) and held-out (b) velocity decoding performance versus total parameter count. Blue solid and orange dashed curves denote Neural BAT and neural-only; gray markers denote baselines. The horizontal axis is log$_2$-scaled.}
\label{fig:neural_bat_parameter_scaling}
\end{figure}

We evaluate the parameter--performance trade-off across Neural BAT scales, comparing each configuration with its neural-only counterpart (Fig.~\ref{fig:neural_bat_parameter_scaling}). 
Neural BAT outperforms neural-only on held-out sessions across all configurations.
Notably, its 20k-parameter variant surpasses all neural-only variants, including the 521k-parameter configuration, demonstrating that the gain cannot be explained by model scale alone.
On held-out sessions, the 20k variant also outperforms the four external baselines in Fig.~\ref{fig:neural_bat_parameter_scaling}, including SNNs with $31$--$195$ times as many parameters. On held-in sessions, the 20k and 227k variants match the 1.2M-parameter bigRSNN and 617k-parameter RAT SNN, respectively.

NeuroBench profiling~\citep{yikNeurobenchFrameworkBenchmarking2025} shows that the 227k-parameter Neural BAT requires 47\%, 66\%, and 95\% fewer effective accumulate (AC) operations per time step than bigRSNN, RAT SNN, and Spikachu, respectively. It also requires 94\% and more than 99.9\% fewer effective multiply--accumulate (MAC) operations than AEGRU and Spikachu, respectively (Table~\ref{tab:synaptic_operations}).
Combined with its higher held-out performance and smaller parameter count, this computational profile highlights Neural BAT as a promising solution for resource-constrained iBMI deployment.

\subsection{BAT Encoder as a Plug-In across Decoders}
To evaluate architectural transferability, we integrate the pretrained BAT Encoder into RAT SNN, AEGRU, bigRSNN, and Spikachu and compare Base, Control, and +BAT variants on Monkeys C and M. 
Control matches the additional training of +BAT without task-state conditioning. 
Across all eight backbone--subject combinations, +BAT achieves higher mean held-out performance than both Base and Control, improving over Base by $1.28$--$21.48$ $R^2\times100$ points. 
In particular, it improves the pretrained RAT SNN by $8.82$ and $13.50$ points on Monkeys C and M, demonstrating that BAT transfers across decoding architectures and complements neural-data pretraining. Results for RAT SNN and AEGRU are shown in Fig.~\ref{fig:bat_plugin_comparison}; bigRSNN and Spikachu results are provided in the supplementary material.

\begin{figure}[t!]
\centering
\includegraphics[width=0.85\columnwidth]
{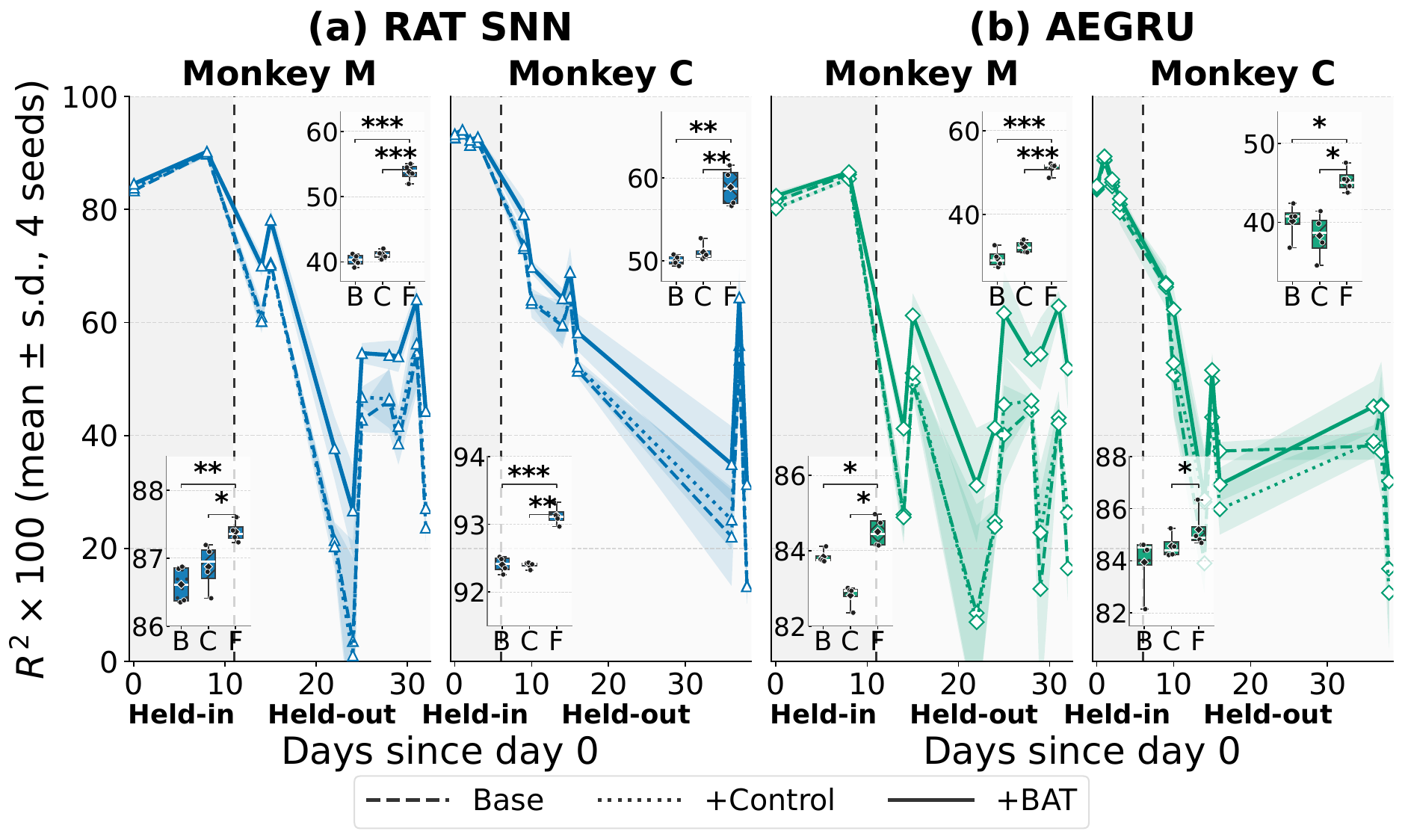}
\caption{BAT Encoder as a plug-in across neural decoders.
Decoding performance of (a) RAT SNN and (b) AEGRU on Monkeys M and C. 
Dashed, dotted, and solid curves denote Base (B), Control (C), and +BAT (F); vertical lines separate held-in and held-out. Insets report seed-wise performance.
Results for bigRSNN and Spikachu are provided in the supplementary
material.}
\label{fig:bat_plugin_comparison}
\end{figure}

\section{Conclusion}

This work reframes continuous motor decoding from neural-only prediction into task-state-conditioned inference. 
We introduce the BAT Encoder to compress task geometry and causal trajectory feedback into a spatially grounded trial state, providing a semantic anchor for session-varying neural evidence.
We instantiate this formulation in Neural BAT, a lightweight SNN that conditions neural evidence on trial state. 
Across four datasets, six subjects, and three motor tasks, Neural BAT achieves improved single-session accuracy and leading held-out performance without external neural-data pretraining or session-specific adaptation, while maintaining a favorable parameter--performance trade-off. 
BAT further improves held-out decoding across four ANN and SNN backbones, demonstrating its transferability and complementarity to neural-data pretraining. 
Together, these results establish task-side conditioning as a general framework for accurate, resource-efficient, and session-robust neural decoding.

\section*{Acknowledgments}
This work is supported by the STI 2030-Major Projects (No.\ 2022ZD0208604), the Lingang Laboratory (Grant No.\ \mbox{LGL-1987-08}), and the Key R\&D Program for Zhejiang (No.\ 2024C03002).

\begin{small}
\bibliography{aaai2027}
\end{small}

\end{document}


\maketitle

\section{Predictive Benefits and Cross-Session Anchoring of Causal Task-State Conditioning}
\label{sec:predictive_complementarity}

\subsection{Problem Formulation}

Let \(\mathbf{X}_t=\mathbf{x}_{1:t}\) denote the history of neural
observations up to time \(t\), \(\mathbf{Z}_t\) the task state causally
constructed from the currently available static task geometry and historical
trajectory feedback, and \(\mathbf{Y}_t\) the kinematic variable to be
predicted, with
\(\mathbb{E}[\|\mathbf{Y}_t\|_2^2]<\infty\). The neural-only decoder and the
decoder conditioned on the BAT state are written as
\begin{equation}
\widehat{\mathbf Y}_t=f_{\theta}(\mathbf X_t),
\qquad
\widehat{\mathbf Y}_t=f_{\theta}(\mathbf X_t,\mathbf Z_t),
\end{equation}
where \(\widehat{\mathbf Y}_t\) denotes the predicted kinematics and
\(f_{\theta}\) is a learnable decoder parameterized by \(\theta\).
We first analyze the predictive value of introducing \(\mathbf Z_t\) within
a session and then examine how \(\mathbf Z_t\), whose task-space semantics
remain consistent, serves as a stable anchor for cross-session decoding.

\subsection{In-Session: Task State Provides Complementary Predictive Information}

Under squared loss, the Bayes-optimal risks when using neural observations
alone and when additionally conditioning on task state are, respectively,
\begin{align}
\mathcal{R}_{X}^{\star}
&=\inf_f\mathbb{E}\!\left[\|\mathbf{Y}_t-f(\mathbf{X}_t)\|_2^2\right],\\
\mathcal{R}_{XZ}^{\star}
&=\inf_g\mathbb{E}\!\left[\|\mathbf{Y}_t-g(\mathbf{X}_t,\mathbf{Z}_t)\|_2^2\right],
\end{align}
where the infima are taken over measurable predictors with finite risk. The
corresponding Bayes-optimal predictors are
\begin{equation}
\boldsymbol{\mu}_{X}
=\mathbb{E}[\mathbf{Y}_t\mid\mathbf{X}_t],
\qquad
\boldsymbol{\mu}_{XZ}
=\mathbb{E}[\mathbf{Y}_t\mid\mathbf{X}_t,\mathbf{Z}_t].
\end{equation}
The difference between the two optimal risks is exactly
\begin{equation}
\label{eq:task_state_bayes_gain}
\mathcal{R}_{X}^{\star}-\mathcal{R}_{XZ}^{\star}
=
\mathbb{E}\!\left[
\|\boldsymbol{\mu}_{XZ}-\boldsymbol{\mu}_{X}\|_2^2
\right].
\end{equation}
Therefore,
\(\mathcal{R}_{XZ}^{\star}\leq\mathcal{R}_{X}^{\star}\), with a strict
inequality if and only if
\begin{equation}
\label{eq:strict_task_state_gain}
\mathbb{P}\!\left(
\boldsymbol{\mu}_{XZ}\neq\boldsymbol{\mu}_{X}
\right)>0.
\end{equation}
In other words, whenever environment structure and trajectory feedback
change the conditional mean of the kinematics given the neural observations,
the BAT state can resolve predictive ambiguity that remains under
neural-only observation.

Equation~\eqref{eq:task_state_bayes_gain} follows directly from the
orthogonal-projection property of conditional expectation under squared
loss. To express this result in a form corresponding to the intuition of
non-orthogonal complementary information, define the neural-only prediction
residual
\begin{equation}
\mathbf R_t
=
\mathbf Y_t-\mathbb E[\mathbf Y_t\mid\mathbf X_t].
\end{equation}
By the tower property of conditional expectation,
Equation~\eqref{eq:task_state_bayes_gain} is equivalent to
\begin{equation}
\label{eq:residual_task_state_gain}
\mathcal R_X^\star-\mathcal R_{XZ}^\star
=
\mathbb E\!\left[
\left\|
\mathbb E[\mathbf R_t\mid\mathbf X_t,\mathbf Z_t]
\right\|_2^2
\right].
\end{equation}
Thus, what is required is not a simple marginal correlation between
\(\mathbf Z_t\) and behavior, but that the task state still explains part of
the neural-only residual after conditioning on the neural history. Whenever
\(\mathbb E[\mathbf R_t\mid\mathbf X_t,\mathbf Z_t]\) is nonzero on a set
of nonzero probability, the task state is conditionally non-orthogonal to
the neural-only residual and yields a strict predictive gain.

In Neural BAT, static task geometry and dynamic trajectory state play
distinct roles. Targets, environmental constraints, and spatial structure
are task-side conditions not explicitly provided by neural observations and
can therefore further narrow the conditional kinematic distribution given
the neural history. The Bayes-risk decomposition above primarily
characterizes the predictive value of this additional conditioning
information. The dynamic branch instead organizes causal position estimates
up to \(t-1\) into a compact recurrent state. Because these estimates
ultimately arise from preceding neural observations and task conditions at
inference, their primary value is not to introduce independent statistical
information, but to provide structured memory for a finite-capacity
streaming decoder. This memory allows the decoder to organize history and
interpret current neural evidence within a consistent task coordinate
system. The static branch therefore supplies task-conditioning information,
whereas the dynamic branch organizes causal state. Their practical benefits
are established by the static/dynamic ablation, the matched neural-only
comparison, and the gain of the full model over its static-only variant.

\subsection{Cross-Session: Task State Removes Session-Dependent Mixing}

The in-session risk decomposition explains why task-state conditioning has
predictive value, but cross-session robustness further depends on whether
this state reduces session-varying components of the mapping. Importantly,
\(\mathbf Z_t\) is not numerically constant: the static geometry is updated
when task conditions change, and trajectory feedback evolves throughout a
trial. Its stability arises because these variables remain in a task
coordinate system with consistent physical meaning, not because the state
itself is constant.

Let \(S\) denote the recording session, and define the task-state-conditioned
conditional mean in session \(s\) as
\begin{equation}
\label{eq:session_conditioned_law}
\mathbf m_s(\mathbf x,\mathbf z)
=
\mathbb E\!\left[
\mathbf Y_t
\mid
\mathbf X_t=\mathbf x,
\mathbf Z_t=\mathbf z,
S=s
\right].
\end{equation}
We do not require this conditional relationship to be identical across
sessions, because representational drift can alter the mapping from neural
activity to kinematics even after conditioning on an explicit task state.
BAT supports cross-session decoding by explicitly observing \(\mathbf z\)
with consistent task-space semantics, thereby avoiding session-dependent
marginalization over possible task states in the neural-only decoder.

Specifically, if the decoder does not explicitly observe \(\mathbf Z_t\),
the neural-only conditional mean in session \(s\) is
\begin{equation}
\label{eq:session_task_state_mixing}
\mathbf m_s^X(\mathbf x)
=
\int
\mathbf m_s(\mathbf x,\mathbf z)
p_s(\mathbf z\mid\mathbf x)
\,\mathrm d\mathbf z,
\end{equation}
where
\(\mathbf m_s^X(\mathbf x)
=
\mathbb E[\mathbf Y_t\mid\mathbf X_t=\mathbf x,S=s]\)
is the neural-only conditional mean in session \(s\), and
\(p_s(\mathbf z\mid\mathbf x)\) is the conditional distribution of task
state \(\mathbf z\) given neural observation \(\mathbf x\) in that
session. This integral shows that, without explicit task-state observation,
the neural-only decoder must marginalize over all possible task states.
Accordingly, the difference between the neural-only conditional means of
sessions \(s\) and \(s'\) can be decomposed exactly as
\begin{align}
&
\mathbf m_s^X(\mathbf x)
-
\mathbf m_{s'}^X(\mathbf x)
\nonumber\\
={}&
\int\!
\left[
\mathbf m_s(\mathbf x,\mathbf z)
-
\mathbf m_{s'}(\mathbf x,\mathbf z)
\right]
p_s(\mathbf z\mid\mathbf x)
\,\mathrm d\mathbf z
\nonumber\\
&+
\int\!
\mathbf m_{s'}(\mathbf x,\mathbf z)
\left[
p_s(\mathbf z\mid\mathbf x)
-
p_{s'}(\mathbf z\mid\mathbf x)
\right]
\,\mathrm d\mathbf z.
\label{eq:session_mapping_decomposition}
\end{align}

Taking session \(s'\) as the reference,
Equation~\eqref{eq:session_mapping_decomposition} separates cross-session
variation in the neural-only mapping into two sources. The first term
measures changes in the conditional relationship between
\(\mathbf m_s(\mathbf x,\mathbf z)\) and
\(\mathbf m_{s'}(\mathbf x,\mathbf z)\) under the same task state. The
second fixes the conditional relationship in session \(s'\) and measures
session-dependent task-state mixing induced by changes between
\(p_s(\mathbf z\mid\mathbf x)\) and
\(p_{s'}(\mathbf z\mid\mathbf x)\). The choice of \(s'\) as the reference
serves only this algebraic decomposition and assigns no special status to
either session.

Once \(\mathbf z\) is observed explicitly, the decoder no longer performs
the task-state marginalization in
Equation~\eqref{eq:session_task_state_mixing}, removing the second source of
cross-session variation. BAT anchoring neither guarantees that
\(\mathbf m_s(\mathbf x,\mathbf z)\) is identical across sessions nor
realigns the drifting neural distribution. Instead, by providing a
conditioning variable with consistent task-space semantics, it reduces the
burden on a neural-only decoder to infer and mix task states solely from
drifting neural activity. The held-out performance and temporal-slope
experiments test whether this mechanism produces observable cross-session
gains in practice.

\subsection{Cross-Session: A Stable Query Attenuates the Propagation of Neural Drift}

In Neural BAT, the statistical interpretation above is instantiated by
feedback-conditioned cross-attention. Consider the linear attention
expression before RLIF activation. The neural-only attention pre-activation
is
\begin{equation}
\mathbf H^{\mathrm{NN}}
=
\mathbf Q_x\mathbf K_x^{\top}\mathbf V_x,
\end{equation}
where \(\mathbf H^{\mathrm{NN}}\) is the attention output before RLIF
activation; \(\mathbf Q_x\), \(\mathbf K_x\), and \(\mathbf V_x\) are the
query, key, and value generated from neural activity; and the subscript
\(x\) denotes their neural origin. Let \(\Delta\mathbf Q_x\),
\(\Delta\mathbf K_x\), and \(\Delta\mathbf V_x\) denote the respective
changes in these representations between two sessions. Ignoring
second-order and higher-order perturbation terms, the first-order change is
\begin{align}
\label{eq:neural_attention_perturbation}
\Delta\mathbf H^{\mathrm{NN}}
\approx{}&
\Delta\mathbf Q_x\mathbf K_x^{\top}\mathbf V_x
+
\mathbf Q_x\Delta\mathbf K_x^{\top}\mathbf V_x\nonumber\\
&+
\mathbf Q_x\mathbf K_x^{\top}\Delta\mathbf V_x.
\end{align}
Thus, neural drift can propagate to the attention output through the query,
key, and value pathways simultaneously.

Neural BAT generates the query from task state while retaining the
neural-derived key and value:
\begin{equation}
\mathbf H^{\mathrm{BAT}}
=
\mathbf Q_z\mathbf K_x^{\top}\mathbf V_x.
\end{equation}
Its first-order change is
\begin{align}
\label{eq:bat_attention_perturbation}
\Delta\mathbf H^{\mathrm{BAT}}
\approx{}&
\Delta\mathbf Q_z\mathbf K_x^{\top}\mathbf V_x
+
\mathbf Q_z\Delta\mathbf K_x^{\top}\mathbf V_x\nonumber\\
&+
\mathbf Q_z\mathbf K_x^{\top}\Delta\mathbf V_x.
\end{align}
If, under matched task states, the cross-session perturbation of the BAT
query is smaller than that of the neural-derived query, i.e.,
\begin{equation}
\|\Delta\mathbf Q_z\|_F
\leq
\rho\|\Delta\mathbf Q_x\|_F,
\qquad 0\leq\rho<1,
\end{equation}
where \(\|\cdot\|_F\) is the Frobenius norm and \(\rho\) upper-bounds the
cross-session perturbation of the BAT query relative to the neural-derived
query, then the first-order drift term along the query pathway is
correspondingly attenuated. Under ideally matched causal task states,
\(\Delta\mathbf Q_z=0\), and the query-drift term induced by
\(\Delta\mathbf Q_x\) in neural-only attention disappears in Neural BAT.
This analysis does not require the neural key and value to remain invariant:
Neural BAT retains both to carry instantaneous movement evidence while using
a query with consistent task-space semantics to anchor their aggregation.

\subsection{Connecting the Theoretical Results to Experimental Evidence}

The preceding analysis provides a mechanistic interpretation, while the
practical benefits are established by the controlled experiments:
\begin{itemize}
    \item single-session performance tests whether the complementary task
    information provided by BAT improves within-session decoding;
    \item the task-state-only control establishes that BAT conditions neural
    evidence rather than replacing neural decoding;
    \item the static/dynamic ablation separates the roles of stable task
    geometry and causal trajectory feedback;
    \item the matched neural-only cross-session comparison and temporal
    slopes test whether BAT maintains a relative advantage on held-out
    sessions; and
    \item the query-only, MLP-only, and dual-path conditioning ablations test
    how task state contributes through distinct conditioning pathways.
\end{itemize}
Together, the in-session derivation shows that BAT can reduce predictive
ambiguity using behavioral information complementary to neural
observations; the cross-session mixing derivation shows that explicit task
state removes a source of state mixing induced by drifting neural activity;
and the attention perturbation analysis shows that Neural BAT structurally
attenuates a first-order neural-drift pathway through the query.
\section{Multi-Timescale Spiking Neuron Dynamics}
\label{sec:rlif}

\subsection{Synaptic LIF Neurons}

Neural BAT uses leaky integrate-and-fire (LIF) neurons as its basic
spike-driven computational units~\citep{maassNetworksSpikingNeurons1997}.
We distinguish the synaptic state
\(\mathbf I_t^l\), the pre-reset membrane potential
\(\mathbf H_t^l\), the post-reset membrane potential
\(\mathbf U_t^l\), and the output spikes \(\mathbf S_t^l\) of layer \(l\).
Let the feedforward drive from the \(B_l\) incoming projection branches be
\begin{equation}
\label{eq:supp_lif_drive}
\mathbf J_t^l
=
\sum_{i=1}^{B_l}
f_{\mathrm{op},i}^l
\left(
\mathbf S_{i,t}^{u}
\right),
\end{equation}
where \(f_{\mathrm{op},i}^l\) denotes a linear or convolutional synaptic
projection and \(\mathbf S_{i,t}^{u}\) denotes its upstream spike input.
The synaptic and membrane states evolve as
\begin{align}
\label{eq:supp_lif_syn}
\mathbf I_t^l
&=
\boldsymbol{\beta}^l\odot\mathbf I_{t-1}^l
+
\mathbf J_t^l,\\
\label{eq:supp_lif_mem}
\mathbf H_t^l
&=
\boldsymbol{\alpha}^l\odot\mathbf U_{t-1}^l
+
\left(1-\boldsymbol{\alpha}^l\right)
\odot\mathbf I_{t-1}^l,\\
\label{eq:supp_lif_spike}
\mathbf S_t^l
&=
\Theta
\left(
\mathbf H_t^l-\boldsymbol{\vartheta}^l
\right),\\
\label{eq:supp_lif_reset}
\mathbf U_t^l
&=
\left(1-\mathbf S_t^l\right)\odot\mathbf H_t^l
+
\mathbf S_t^l\odot\mathbf U_{\mathrm{reset}}^l .
\end{align}
Here, \(\Theta(\cdot)\) is the Heaviside step function,
\(\boldsymbol{\vartheta}^l\) is the firing threshold, and
\(\odot\) denotes element-wise multiplication.

\subsection{Recurrent LIF State Updates}

The recurrent LIF (RLIF) units used by the BAT Encoder and the spiking
decoder augment the feedforward drive with a causal intra-layer recurrent
projection:
\begin{align}
\label{eq:supp_rlif_drive}
\mathbf J_t^l
= {}&
\sum_{i=1}^{B_l}
f_{\mathrm{op},i}^l
\left(
\mathbf S_{i,t}^{u}
\right)
+
f_{\mathrm{rec}}^l
\left(
\mathbf S_{t-1}^l
\right),\\
\label{eq:supp_rlif_syn}
\mathbf I_t^l
={}&
\boldsymbol{\beta}^l\odot\mathbf I_{t-1}^l
+
\mathbf J_t^l .
\end{align}
The membrane integration, spike generation, and reset then follow
Equations~\eqref{eq:supp_lif_mem}--\eqref{eq:supp_lif_reset}. The
recurrent term uses the spikes \(\mathbf S_{t-1}^l\) emitted by the same
layer \(l\) at the preceding time step. During training,
\(f_{\mathrm{rec}}^l\) is implemented as a reparameterizable fully
connected projection. Its training-time branches are folded into one
equivalent linear mapping for inference, so recurrence enriches temporal
dynamics without changing the single-path deployment graph.

\subsection{Learnable Heterogeneous Time Constants}

Neural BAT uses neuron-wise membrane and synaptic decay factors to
represent multiple temporal scales within the same layer
~\citep{perez-nievesNeuralHeterogeneityPromotes2021}. For neuron \(j\) in
layer \(l\), the positive effective time constants and their decay factors
are parameterized as
\begin{align}
\label{eq:supp_lif_decay}
\widetilde{\tau}_{\mathrm{mem},j}^l
&=
\tau_{\mathrm{mem}}^l
\operatorname{softplus}(p_{\mathrm{mem},j}^l),\\
\alpha_j^l
&=
\exp
\left(
-\frac{\Delta t}{\widetilde{\tau}_{\mathrm{mem},j}^l}
\right),\\
\widetilde{\tau}_{\mathrm{syn},j}^l
&=
\tau_{\mathrm{syn}}^l
\operatorname{softplus}(p_{\mathrm{syn},j}^l),\\
\beta_j^l
&=
\exp
\left(
-\frac{\Delta t}{\widetilde{\tau}_{\mathrm{syn},j}^l}
\right).
\end{align}
The softplus parameterization keeps the effective time constants positive,
while the neuron-wise parameters allow fast and slow responses to coexist.
We use \(\Delta t=4\,\mathrm{ms}\); the base hidden-layer constants are
\(\tau_{\mathrm{mem}}=20\,\mathrm{ms}\) and
\(\tau_{\mathrm{syn}}=10\,\mathrm{ms}\), with their neuron-wise scaling
parameters optimized jointly with the network.

The Heaviside function is retained in the forward pass. During
backpropagation, its zero-almost-everywhere derivative is replaced by a
fast-sigmoid surrogate derivative~\citep{neftciSurrogateGradientLearning2019}:
\begin{equation}
\label{eq:supp_surrogate}
\frac{\partial \mathbf S_t^l}
{\partial \mathbf H_t^l}
\approx
\frac{1}
{\left(
1+\gamma
\left|
\mathbf H_t^l-\boldsymbol{\vartheta}^l
\right|
\right)^2},
\end{equation}
where \(\gamma=20\) controls the surrogate slope. This approximation is
used only for gradient computation and does not alter binary spike
generation in the forward pass.

\subsection{Multi-Timescale Leaky-Integrator Readouts}

The position and velocity outputs are continuous and are therefore
decoded with leaky-integrator (LI) neurons. LI neurons retain synaptic and
membrane leakage but omit thresholding, spike generation, and reset. For
kinematic output \(r\in\{\mathrm{pos},\mathrm{vel}\}\) and readout head
\(h\), the dynamics are
\begin{align}
\label{eq:supp_li_syn}
\mathbf I_t^{r,h}
&=
\beta_{r,h}\mathbf I_{t-1}^{r,h}
+
W_{r,h}\mathbf U_t^{\mathrm{spk}},\\
\label{eq:supp_li_mem}
\mathbf Y_t^{r,h}
&=
\alpha_{r,h}\mathbf Y_{t-1}^{r,h}
+
\left(1-\alpha_{r,h}\right)
\mathbf I_{t-1}^{r,h}.
\end{align}
Here, \(\mathbf U_t^{\mathrm{spk}}\) is the fused spike representation
produced by the Neural BAT decoder. Each of the position and velocity
readouts contains five LI heads with distinct synaptic/membrane base time
constants:
\[
(10,50),\ (5,20),\ (20,20),\ (10,30),\ (30,100)\ \mathrm{ms},
\]
where each pair lists
\((\tau_{\mathrm{syn}},\tau_{\mathrm{mem}})\). Their continuous membrane
states are averaged:
\begin{equation}
\label{eq:supp_li_average}
\widehat{\mathbf y}_t^r
=
\frac{1}{5}
\sum_{h=1}^{5}
\mathbf Y_t^{r,h}.
\end{equation}
The parallel position and velocity modules have independent projections
and LI states. The velocity output provides the instantaneous control
signal, whereas the position output supplies the causal feedback used to
update the subsequent BAT state.

\section{Structural Reparameterization}
\label{sec:reparameterization}

Structural reparameterization uses multi-branch structures and batch
normalization (BN) to improve optimization during training, then exactly
folds these branches into a single-path affine mapping before inference.
Folding is restricted to consecutive linear or convolutional operations and
never crosses LIF/RLIF spike generation, membrane updates, or reset.
Consequently, it leaves the temporal dynamics of the SNN unchanged.

\subsection{Rep-Linear}

During training, Rep-Linear consists of a Linear--BN branch and an optional
identity--BN branch:
\begin{equation}
\mathcal R_{\mathrm L}(\mathbf x)
=
\operatorname{BN}_{\mathrm{lin}}
(W\mathbf x+\mathbf b)
+
\operatorname{BN}_{\mathrm{id}}(\mathbf x).
\end{equation}
For any affine branch
\(\mathcal A_i(\mathbf x)=A_i\mathbf x+\mathbf b_i\), BN in inference mode
can be written as
\begin{align}
\operatorname{BN}_i(\mathcal A_i(\mathbf x))
&=
\overline A_i\mathbf x+\overline{\mathbf b}_i,\\
\overline A_i
&=
D_iA_i,\\
\overline{\mathbf b}_i
&=
D_i(\mathbf b_i-\boldsymbol\mu_i)+\boldsymbol\beta_i,\\
D_i
&=
\operatorname{Diag}\!\left(
\frac{\boldsymbol\gamma_i}
{\sqrt{\boldsymbol\sigma_i^2+\epsilon}}
\right),
\end{align}
where \(\boldsymbol\mu_i\), \(\boldsymbol\sigma_i^2\),
\(\boldsymbol\gamma_i\), and \(\boldsymbol\beta_i\) are the BN running
mean, running variance, scale, and bias, respectively. With
\(A_{\mathrm{lin}}=W\), \(\mathbf b_{\mathrm{lin}}=\mathbf b\),
\(A_{\mathrm{id}}=I\), and \(\mathbf b_{\mathrm{id}}=\mathbf0\),
the two folded branches sum to
\begin{equation}
W_{\mathrm L}^{\mathrm{eq}}
=
\overline A_{\mathrm{lin}}+\overline A_{\mathrm{id}},
\qquad
\mathbf b_{\mathrm L}^{\mathrm{eq}}
=
\overline{\mathbf b}_{\mathrm{lin}}
+\overline{\mathbf b}_{\mathrm{id}}.
\end{equation}
Thus, the training-time Rep-Linear is exactly replaced by a standard Linear
layer at inference. When the identity branch is disabled, only the folded
parameters of the Linear--BN branch remain.

\subsection{Rep-Conv}

Rep-Conv contains multiple parallel Conv1D--BN branches during training and
has the general form
\begin{equation}
\mathcal R_{\mathrm C}(\mathbf X)
=
\sum_{k\in\mathcal K}
\operatorname{BN}_k
(\mathcal W_k*\mathbf X+\mathbf b_k)
+
\operatorname{BN}_{\mathrm{id}}(\mathbf X),
\end{equation}
where \(\mathcal K=\{1,3,\ldots\}\) is the set of kernel sizes. We use
kernel-3, kernel-1, and identity branches. The identity branch can be
represented by an identity kernel whose only nonzero entries lie at the
kernel center. We first obtain
\(\overline{\mathcal W}_k\) and \(\overline{\mathbf b}_k\) for each branch
using the BN-folding equations above, center-pad the smaller kernels to the
largest kernel size, and then sum them:
\begin{align}
\mathcal W_{\mathrm C}^{\mathrm{eq}}
&=
\sum_{k\in\mathcal K\cup\{\mathrm{id}\}}
\operatorname{Pad}
(\overline{\mathcal W}_k),\\
\mathbf b_{\mathrm C}^{\mathrm{eq}}
&=
\sum_{k\in\mathcal K\cup\{\mathrm{id}\}}
\overline{\mathbf b}_k.
\end{align}
The multi-branch Rep-Conv is therefore replaced by one equivalent Conv1D at
inference.

\subsection{Merging Rep-Linear and Rep-Conv into a Linear Layer}

When Rep-Conv and Rep-Linear receive the same fixed-size input and their
outputs are summed before entering LIF/RLIF, the folded convolution can also
be represented as a linear mapping. After flattening the input,
\begin{equation}
\operatorname{vec}
(\mathcal W_{\mathrm C}^{\mathrm{eq}}*\mathbf X
+\mathbf b_{\mathrm C}^{\mathrm{eq}})
=
T_{\mathrm C}\operatorname{vec}(\mathbf X)
+\mathbf c_{\mathrm C},
\end{equation}
where \(T_{\mathrm C}\) is the equivalent matrix determined by the
convolution kernel, padding, and channel connectivity. The parallel
Rep-Conv and Rep-Linear therefore satisfy
\begin{align}
\mathbf y
={}&
T_{\mathrm C}\operatorname{vec}(\mathbf X)
+\mathbf c_{\mathrm C}
+W_{\mathrm L}^{\mathrm{eq}}\operatorname{vec}(\mathbf X)
+\mathbf b_{\mathrm L}^{\mathrm{eq}}\\
={}&
W_{\mathrm{CL}}^{\mathrm{eq}}
\operatorname{vec}(\mathbf X)
+\mathbf b_{\mathrm{CL}}^{\mathrm{eq}},
\end{align}
where
\begin{equation}
W_{\mathrm{CL}}^{\mathrm{eq}}
=T_{\mathrm C}+W_{\mathrm L}^{\mathrm{eq}},
\qquad
\mathbf b_{\mathrm{CL}}^{\mathrm{eq}}
=\mathbf c_{\mathrm C}+\mathbf b_{\mathrm L}^{\mathrm{eq}}.
\end{equation}
This shows that parallel Rep-Conv and Rep-Linear projections can be
converted exactly into one Linear layer for deployment. If a Conv layer is
followed sequentially by a Linear layer without an intervening spiking
nonlinearity, the same derivation gives the equivalent weight
\(W_{\mathrm L}^{\mathrm{eq}}T_{\mathrm C}\) and bias
\(W_{\mathrm L}^{\mathrm{eq}}\mathbf c_{\mathrm C}
+\mathbf b_{\mathrm L}^{\mathrm{eq}}\).

\subsection{Folding the Static, Dynamic, and Fusion Mappings of the BAT Encoder}

Let \(\mathbf s_t\) and \(\mathbf d_t\) denote the flattened inputs of the
static task state and dynamic position history, respectively. Before the
fusion RLIF, the BAT Encoder computes
\begin{align}
\mathbf h_t^{\mathrm{st}}
&=W_{\mathrm{st}}\mathbf s_t+\mathbf b_{\mathrm{st}},\\
\mathbf h_t^{\mathrm{dyn}}
&=W_{\mathrm{dyn}}\mathbf d_t+\mathbf b_{\mathrm{dyn}},\\
\mathbf q_t^{\mathrm{pre}}
&=W_{\mathrm{fus}}
[\mathbf h_t^{\mathrm{st}};\mathbf h_t^{\mathrm{dyn}}]
+\mathbf b_{\mathrm{fus}}.
\end{align}
Partition the fusion weight according to the static and dynamic branches:
\begin{equation}
W_{\mathrm{fus}}
=
[W_{\mathrm{fus}}^{\mathrm{st}}\;
 W_{\mathrm{fus}}^{\mathrm{dyn}}].
\end{equation}
Substituting the two branches into the fusion mapping gives
\begin{align}
\mathbf q_t^{\mathrm{pre}}
={}&
\underbrace{W_{\mathrm{fus}}^{\mathrm{st}}W_{\mathrm{st}}}
_{W_{\mathrm{st}}^{\mathrm{eq}}}\mathbf s_t
+
\underbrace{W_{\mathrm{fus}}^{\mathrm{dyn}}W_{\mathrm{dyn}}}
_{W_{\mathrm{dyn}}^{\mathrm{eq}}}\mathbf d_t
+
\mathbf b_{\mathrm{BAT}}^{\mathrm{eq}},\\
\mathbf b_{\mathrm{BAT}}^{\mathrm{eq}}
={}&
W_{\mathrm{fus}}^{\mathrm{st}}\mathbf b_{\mathrm{st}}
+W_{\mathrm{fus}}^{\mathrm{dyn}}\mathbf b_{\mathrm{dyn}}
+\mathbf b_{\mathrm{fus}}.
\end{align}
At deployment, the two hidden representations therefore need not be
generated before fusion. Instead, the static and dynamic inputs pass through
their respective direct Linear projections, whose outputs are summed to
drive the same RLIF. The static projection can still be cached while the
environment remains unchanged. The recurrent projection of the RLIF is
folded separately and is never merged across its membrane update, spike
generation, or reset.

\subsection{Use of Reparameterized Projections in Neural BAT}

\textbf{Neural-activity projections to \(K/V\).}
The neural input first passes through parallel Rep-Conv1D and Rep-Linear
branches. After training, each \(K\) and \(V\) projection is merged into one
Linear layer, followed by an LIF neuron that generates the binary spike key
and spike value.

\textbf{RLIF recurrent projections.}
An RLIF maps output spikes from the preceding time step through a
Rep-Linear as part of the current synaptic input. At deployment, this
Rep-Linear is folded into one recurrent Linear layer, while the temporal
state update of the RLIF remains unchanged.

\textbf{MLP/fusion projections.}
The attention output, neural shortcut, and BAT shortcut each use a
Rep-Linear for dimensional matching before entering the fusion RLIF.
Because they originate from different inputs, the three projections are
folded independently into Linear layers, and their outputs remain summed
before the same fusion RLIF.

\section{Data Preprocessing and Dataset Splits}
\label{sec:dataset}

\subsection{Unified Timeline and Causal Sample Construction}

All datasets are aligned to a discrete \(4\,\mathrm{ms}\) temporal grid.
Cortical spike events within each bin are aggregated into the corresponding
neural input channels, and two-dimensional position and velocity are
synchronized to the same grid. This processing provides a consistent
input--output timing definition across datasets with different original
sampling rates while preserving fine-grained temporal structure for SNN
modeling.

Overlapping sequences are constructed only after the trial-level training
and validation partitions have been fixed. BAT Encoder pretraining uses
\(1\,\mathrm{s}\) sequences (250 steps), whereas Neural BAT decoder training
uses \(2\,\mathrm{s}\) sequences (500 steps). Because data partitioning
precedes window extraction, a trial and its overlapping windows cannot
appear across different training, validation, or test sets. At test time,
long sequences are not repartitioned into independent short windows.
Instead, continuous trials or long sequences are retained to evaluate
causal decoding under persistent recurrent-state updates and autoregressive
feedback.

\subsection{Task-State and Trial-Map Construction}

At time step \(t\), the BAT input uses only task variables that have already
been presented by the experimental system and position feedback up to
\(t-1\). The static branch contains the currently presented target,
environment boundaries, and obstacle geometry; unrevealed targets and
future task events never enter the model. The dynamic input is a
finite history of past position states. The original configuration in
Table~\ref{tab:supp_training_hparams} specifies four steps
(\(16\,\mathrm{ms}\)); the supplementary CO intervention protocols report
their history settings separately. At the start of each trial, the BAT Encoder,
decoder RLIFs, LI readouts, and dynamic-history cache are reset using the
same rules during training and testing. The position cache is initialized
from the cursor state available to the task interface at trial onset.
During training, scheduled sampling may use ground-truth positions only from
\(t-1\) or earlier; testing uses historical predictions exclusively.
The trial-map standardization below uses training-set position
statistics. After initialization, the decoder uses the presented task cues
and its own previous predictions at each step. Current and future
ground-truth kinematics are used only for scoring.

We construct the trial map for BAT Encoder pretraining using a fixed
rasterization operator. We standardize each physical position \(\mathbf p\) as
\(\widetilde{\mathbf p}=(\mathbf p-\boldsymbol\delta-\boldsymbol\mu)\oslash
\boldsymbol\sigma\), where \(\boldsymbol\delta\) is the coordinate offset
and \(\boldsymbol\mu\) and \(\boldsymbol\sigma\) are the per-axis means and
standard deviations of the training positions. The operator \(\oslash\)
denotes elementwise division. We map the standardized
range \([-\kappa,\kappa]^2\) linearly to a \(400\times400\)-pixel canvas
and clip coordinates at its boundaries. Here, \(\kappa\) is the canvas
half-width in standardized units. The \(\mathrm{env}\) channel represents
each obstacle as a filled rectangle defined by its center, width, and
height. The \(\mathrm{task}\) channel marks the target location with a
square of fixed size. At time step \(t\), the \(\mathrm{motion}\) channel
accumulates the trajectory through \(t-1\), preserving its spatial extent
on the same canvas. The three
channels form a \(3\times400\times400\) trial map, which is downsampled to
\(3\times100\times100\) by \(4\times4\) max pooling and used as the
reconstruction target during BAT Encoder pretraining.

At step \(t\), the BAT Encoder receives static task geometry and a finite
history of recent positions. Reconstructing the full trajectory through
\(t-1\) from these inputs trains the RLIF state to retain information
beyond the explicit history window while preserving temporal causality.

\paragraph{Task-interface inputs.}
In center-out (CO) tasks, the target coordinate is supplied by the task
controller when the instructed target is presented. In random target
tasks (RTT), the active target is refreshed when the next target is
revealed. In MAZE, the interface also supplies the task's obstacle
centers and sizes for the current layout. The task interface supplies
the initial cursor position at trial onset. The \(4\,\mathrm{ms}\) decoder
updates then feed back the model's preceding position estimate, or the
integrated predicted-velocity state in the specified interface variants.
Static fields update at task events; recurrent and position-history
states evolve at each decoding step.

\subsection{Single-Session and Cross-Session Protocols}

Our evaluation covers four neural datasets, six nonhuman primates, and three
forelimb movement tasks: CO, RTT, and MAZE. Every dataset is partitioned at
the trial level rather than by randomly mixing time points.

\textbf{Trial-level data partitions.}
We follow the RAT SNN partitioning protocol for Monkeys I, L, and T
and for the Neural Latents Benchmark (NLB) datasets MC\_MAZE and
MC\_RTT~\citep{yangPretrainingReparametrizedSelfattention2025}.
Within each session, we use \(65\%\) of trials for training, \(10\%\) for
validation, and \(25\%\) for testing. MC\_MAZE contains recordings from
Jenkins (Monkey Je). MC\_RTT contains recordings from Indy (Monkey I)
in sessions distinct from those reported separately for Monkey I.

For Monkey C and Monkey M, we follow the CRRL evaluation
protocol~\citep{tanCRRLLearningChannelinvariant2025a} and split trials into
\(80\%/10\%/10\%\) training, validation, and test sets. All partitions are
defined at the trial level before overlapping sequences are extracted from
the training and validation trials, ensuring that a trial and its derived
windows never cross data partitions.

\textbf{Single-session.}
BAT Encoder pretraining and Neural BAT decoder training use only the
training split of the target session. The validation split is used for model
selection and early stopping, and the test split is excluded from parameter
updates and model selection. This protocol is used for the single-session
decoding experiments in main-paper Table~1. Neural BAT uses no
additional neural-data pretraining, whereas the compared bigRSNN, RAT SNN,
and Spikachu baselines first undergo cross-session pretraining and are then
fine-tuned on the target session. The table therefore compares Neural BAT
trained only on target-session data against baselines that use
cross-session neural-data pretraining.

\textbf{Cross-session.}
Sessions from each subject are partitioned chronologically into held-in and
held-out sets, as detailed in
Table~\ref{tab:supp_cross_session_split}. The BAT Encoder, Neural BAT
decoder, and all data-dependent training procedures are restricted to the
training splits of held-in sessions. Held-in validation data are used for
model selection, whereas held-out sessions are used only for direct
evaluation, without parameter updates, model selection, or session-specific
adaptation. The cross-session baseline comparison and task-state
ablation use this split (main-paper Tables~2 and~3), as do the stability
analysis (main-paper Fig.~3), parameter scaling (main-paper Fig.~4),
and BAT plug-in experiments (main-paper Fig.~5). Detailed ablations in
the supplementary material follow the same partition. For Monkey I, the
first 12 recorded segments contain different electrode counts and
neuromodulation experiments~\cite{odohertyNonhumanPrimateReaching2017}; we therefore evaluate
cross-session Neural BAT using the complete continuous recordings from
September 2016 onward. I-03 was recorded after I-37 and is consequently
treated as the final held-out session.

\begin{table}[t!]
\centering
\small
\setlength{\tabcolsep}{4pt}
\begin{tabular}{llll}
\toprule
Subject & Task & Held-in sessions & Held-out sessions \\
\midrule
Monkey C & CO  & C-01--04 & C-05--12 \\
Monkey M & CO  & M-01--02 & M-03--11 \\
Monkey T & CO/RTT & T-05--06, T-17--19 & T-20--26 \\
Monkey I & RTT & I-13--15 & I-16--37, I-03 \\
\bottomrule
\end{tabular}
\caption{Held-in and held-out session partitions used for cross-session
evaluation. Sessions are ordered by recording date. I-03 was recorded
after I-37 and is therefore the final held-out session.}
\label{tab:supp_cross_session_split}
\end{table}

\paragraph{Coordinate and session aggregation.}
Within each scored session, we compute the coefficient of determination
separately for each valid coordinate using the scored time points, then
average the coordinate scores. A change of one point in \(R^2\times100\)
corresponds to a change of 0.01 in \(R^2\). For paired comparisons,
model scores are matched by recording session and training seed.

\textbf{Statistics and significance tests.}
All comparisons between Neural BAT and neural-only use four matched seeds.
For each seed, we average performance separately over held-in and held-out
sessions and linearly regress session-wise velocity-decoding
\(R^2\times100\) against recording day relative to day 0; the resulting
slope is denoted the decoder slope \(k\). Paired gain is defined within the
same seed and session as Neural BAT minus neural-only.
\(G^{\mathrm{all}}\) and \(G^{\mathrm{out}}\) are obtained by fitting the
paired gain over recording days for all sessions and held-out sessions,
respectively, and are reported as changes per 10 days. The one-sided
paired \(t\)-tests in main-paper Fig.~3(c) use seeds as pairs and test
for a higher mean or a larger \(k\) with Neural BAT. Section~\ref{sec:supp_session_inference}
reports the separate analysis across recording sessions.

\begin{table}[h]
\centering
\small
\setlength{\tabcolsep}{2.5pt}
\begin{tabular}{@{}p{0.62\columnwidth}p{0.30\columnwidth}@{}}
\toprule
Parameter & Setting \\
\midrule
Bin width & \(4\,\mathrm{ms}\) \\
Dynamic position history & \(\tau=4\) steps (\(16\,\mathrm{ms}\))\\
BAT Encoder training sequence & \(1\,\mathrm{s}\) (250 steps)\\
BAT Encoder training batch size & 180 \\
BAT Encoder maximum epochs & 80 \\
BAT Encoder early-stopping patience & 40 \\
Neural BAT training sequence & \(2\,\mathrm{s}\) (500 steps)\\
Neural BAT training batch size & 1200 \\
Neural BAT maximum epochs & 800 \\
Neural BAT early-stopping patience & 120 \\
Optimizer & SMORMS3 \\
Initial learning rate & \(2\times10^{-3}\) \\
Learning-rate schedule & Cosine annealing \\
Early-stopping minimum improvement & \(2\times10^{-5}\) \\
Validation-loss EMA coefficient & 0.5 \\
Dropout & 0.3 \\
Surrogate slope & 20 \\
Teacher forcing & \(0.8\rightarrow0\) (first 30\% of epochs)\\
ALB strength / threshold & \(100/10^{-3}\) \\
Attention heads & 4 \\
Default model size & 226,864 (227k)\\
Default latent token shape & \(192\times1\) \\
Default MLP hidden size & 128 \\
Rep-Conv kernel size & 3 \\
\bottomrule
\end{tabular}
\caption{Main preprocessing and training hyperparameters of Neural BAT.}
\label{tab:supp_training_hparams}
\end{table}

\section{Training and Implementation Details}
\label{sec:training}

\subsection{Two-Stage Optimization}

Neural BAT follows the same two-stage training procedure described in the
main paper. The first stage trains the BAT Encoder using task-side
information alone. We optimize the BAT Encoder \(E_{\phi}\) together with
the trial-map decoder \(D_{\psi}\), enabling the compact RLIF state to
reconstruct a trial map with explicit spatial semantics. In the second
stage, \(D_{\psi}\) is removed and the pretrained
\(E_{\phi^\star}\) is frozen; only the neural-decoding backbone and the
independent position and velocity LI readouts are optimized. This division
preserves the task-space semantics acquired by the BAT representation while
learning the neural-to-kinematic mapping and allows the same BAT Encoder to
be reused across sessions and decoding backbones with compatible task-state
definitions.

\subsection{BAT Encoder Reconstruction Objective}

The three trial-map channels use a weighted reconstruction loss with channel
weights
\[
(w_{\mathrm{env}},w_{\mathrm{task}},w_{\mathrm{motion}})
=(1,20,20).
\]
The environment channel directly uses its original binary target. Because
the task and motion channels are spatially sparse, we construct their
supervision maps with curriculum Gaussian diffusion. This enables the model
to learn stable spatial-neighborhood responses early in training and
progressively increase localization resolution. The Gaussian kernel for the
task channel is annealed from \((k,\sigma)=(21,3)\) to \((1,0.6)\), while
the motion kernel is annealed from \((5,1)\) to \((1,0.3)\). Let
\(E_{\mathrm{recon}}\) denote the maximum number of BAT Encoder pretraining
epochs. The curriculum coefficient is
\begin{equation}
q_e=
\frac{1+\cos\!\left(
\pi\min\{e/(0.75E_{\mathrm{recon}}),1\}
\right)}{2}.
\end{equation}
The kernel size and standard deviation are updated as
\(a(e)=a_{\mathrm{end}}+
(a_{\mathrm{start}}-a_{\mathrm{end}})q_e\), with the kernel size rounded
to the nearest positive odd integer. The training and validation sets use
the same curriculum kernel at each epoch. Checkpoints are selected by the
lowest validation loss with early stopping. The best checkpoint is
typically selected at 40--60 epochs and may therefore correspond to an
intermediate curriculum stage before annealing reaches \(k=1\).

Consequently, a raw reconstruction of the target channel may appear as a
compact circular spatial response centered at the ground-truth target rather
than a single pixel. For visualization, we mark the reconstruction center
using the response peak or centroid and display the ground-truth target
center alongside it, directly exposing the task-space semantics retained by
the BAT representation. This center extraction is used only to interpret
the reconstruction and does not participate in BAT Encoder training or
subsequent Neural BAT inference.

\subsection{Decoder Objective and Spiking-Activity Regularization}

After freezing the BAT Encoder, we train the Neural BAT decoder with the
joint position--velocity prediction loss \(\mathcal L_{\mathrm{pred}}\)
defined in the main paper, assigning equal weights to the position and
velocity terms. To prevent prolonged silence in deep SNN layers during early
optimization, we apply an activity lower-bound (ALB) regularizer to hidden
layers that generate spikes:
\begin{equation}
\mathcal L_{\mathrm{ALB}}
=
\lambda_{\mathrm{ALB}}
\frac{1}{N}
\sum_{i=1}^{N}
\left[
\max\left(0,\phi_{\mathrm{ALB}}-\mathrm{fr}_i\right)
\right]^2,
\end{equation}
where \(\mathrm{fr}_i\) is the mean activity rate of the \(i\)-th spiking
unit over the current sequence,
\(\lambda_{\mathrm{ALB}}=100\), and
\(\phi_{\mathrm{ALB}}=10^{-3}\). The training objective is
\(\mathcal L_{\mathrm{pred}}+\mathcal L_{\mathrm{ALB}}\). The forward pass
retains the Heaviside firing function, whereas backpropagation uses a
fast-sigmoid surrogate gradient with slope 20. This substitution affects
only gradient computation and leaves the binary spikes in the forward pass
unchanged.

\subsection{Scheduled Sampling and Causal Inference}

Let \(E_{\mathrm{dec}}\) denote the maximum number of decoder training
epochs, with an annealing interval
\(E_{\mathrm{tf}}=0.3E_{\mathrm{dec}}\). The teacher-forcing probability is
cosine-annealed from \(p_{\mathrm{start}}=0.8\) to
\(p_{\mathrm{end}}=0\):
\begin{align}
c_e
&=
\begin{cases}
\frac{1+\cos(\pi e/E_{\mathrm{tf}})}{2},
& e\leq E_{\mathrm{tf}},\\
0, & e>E_{\mathrm{tf}},
\end{cases}\\
p_e
&=
p_{\mathrm{end}}
+\left(p_{\mathrm{start}}-p_{\mathrm{end}}\right)c_e.
\end{align}
At each time step, an independent Bernoulli variable determines whether the
ground-truth position from the preceding step or the stop-gradient model
prediction is written into the next dynamic state. To ensure that model
selection is based on fully autoregressive conditions, early stopping is
enabled only after teacher-forcing annealing is complete. At inference,
\(p_e=0\); the model can access only current and historical neural
observations, causally available task states, historical predictions, and
recurrent states.

\subsection{Optimization Settings and Main Hyperparameters}

Both stages use fluctuation-driven initialization, the SMORMS3 optimizer,
and a cosine learning-rate schedule. Unless otherwise specified for an
individual experiment, the main training and model hyperparameters are
summarized in Table~\ref{tab:supp_training_hparams}.

Except for the parameter--performance scaling experiments, all
single-session and cross-session results use the default Neural BAT with
226,864 parameters, abbreviated as 227k in the main paper. Its MLP hidden
size is 128 and its latent token shape is \(192\times1\). Main-paper
Fig.~4 constructs different model scales by jointly varying the MLP hidden
size and latent token shape and pairs every Neural BAT configuration with a
neural-only counterpart of the corresponding scale. This comparison
separates the effect of BAT conditioning from that of parameter expansion
alone.

\subsection{Position-Head and Integrated-Velocity Feedback}
\label{sec:supp_integrated_feedback}

The main decoder predicts both velocity and position. In its default
interface (A), the predicted position is written to the task history.
In interface B, the cursor state is updated by forward integration of the
decoder's predicted velocity, \(\mathbf p^{\rm int}_{t+1}
=\mathbf p^{\rm int}_{t}+0.004\,\widehat{\mathbf v}_{t}\), in physical
position units. The next prediction reads this updated state. Both
interfaces use the same trial-onset cursor, task geometry, frozen
checkpoint, and recurrent-state reset, and B uses its own predictions
throughout the rollout. This experiment applies the interface change to
the complete Neural BAT decoder; Section~\ref{sec:baselines} also
describes the velocity-integrated interface used in the plug-in protocol.

We evaluated four matched seeds on C-05--12 (1,682 trials) and M-03--11
(1,837 trials), with the archived evaluation transforms. Table~\ref{tab:supp_integrated_feedback}
reports the within-subject comparisons. In interface B, integrated cursor
root mean squared error (RMSE) was \(18.4\%\) lower on C and \(29.1\%\)
lower on M than for the neural-only decoder. The effect of switching
interfaces on velocity decoding differed across animals: C favored A
and M favored B, while B outperformed neural-only on both. These
measurements describe causal replay of recorded trials.

\begin{table}[t]
\centering
\small
\setlength{\tabcolsep}{4pt}
\begin{tabular}{lcc}
\toprule
Velocity \(R^2\) & Monkey C & Monkey M \\
\midrule
Neural-only & 0.5140 & 0.3615 \\
Neural BAT (A) & 0.6655 & 0.5778 \\
Neural BAT (B) & 0.6448 & 0.6314 \\
B minus A & \(-0.0207\) & \(+0.0535\) \\
Paired 95\% CI & \([-0.0396,-0.0044]\) & \([0.0243,0.0967]\) \\
\midrule
Cursor RMSE & Monkey C & Monkey M \\
\midrule
Neural-only & 0.1672 & 4.1202 \\
Neural BAT (A) & 0.1329 & 3.2176 \\
Neural BAT (B) & 0.1365 & 2.9214 \\
\bottomrule
\end{tabular}
\caption{Feedback-interface comparison on held-out
CO sessions. Cursor errors use the physical coordinate units of each
dataset; the intervals apply to the paired velocity \(R^2\) contrast.}
\label{tab:supp_integrated_feedback}
\end{table}

\subsection{Computational Resources and Training Time}

The BAT Encoder is trained on a single NVIDIA RTX 6000D, while all other
model variants are trained on a single NVIDIA RTX 4090D. For Monkey C, BAT
Encoder pretraining takes approximately 10 hours, and joint Neural BAT
training over four held-in sessions takes approximately 24 hours. These are
single-GPU wall-clock training times under the corresponding default
configurations.

\subsection{NeuroBench Operation-Counting Protocol}

Effective synaptic operations in the main paper are measured using a unified
NeuroBench profiling protocol~\citep{yikNeurobenchFrameworkBenchmarking2025}.
All models are evaluated with \(4\,\mathrm{ms}\) bins and
\(2\,\mathrm{s}\) test sequences (500 steps), using a profiling batch size
of 1 without shuffling. For models containing structural
reparameterization branches, all training-time branches are first folded
into their equivalent single-path deployment graph.

Effective MACs and ACs are counted from the actual nonzero activity in each
sequence and reported as the mean operation count per time step. For Neural
BAT, profiling covers the complete learnable deployment path, including the
BAT Encoder, neural-decoding backbone, and LI readouts. Results in the
main-paper table are aggregated over four seeds, aligning the computational
comparison with the decoding results under the same test protocol.

\section{Baseline Configuration Details}
\label{sec:baselines}

\subsection{Unified Single-Session Baseline Protocol}

GRU, AEGRU, Spikachu, bigRSNN, and RAT SNN in main-paper Table~1 are
configured following their respective papers and public
implementations~\citep{wangLeveragingRecurrentNeural2024a,
mentzelopoulosScalableCausalEnergy2025b,
liuDecodingFingerVelocity2024a,
yangPretrainingReparametrizedSelfattention2025}.
For results reproduced in this work, we retain the recommended architecture
and training procedure of each method and use four seeds throughout. The
validation split is used for checkpoint selection, the test split is used
only for final evaluation, and the table reports means and standard
deviations. bigRSNN, RAT SNN, and Spikachu use multi-session pretraining
followed by fine-tuning on the target session. We use the published
Spikachu scores for MC\_MAZE and MC\_RTT~\citep{mentzelopoulosScalableCausalEnergy2025b}.

\paragraph{Result provenance and evaluation labels.}
In main-paper Table~2,
Aligned FA and CRRL use the same day-zero Wiener-filter reference and
are shown as point estimates. The NoMAD reproduction uses the target
calibration split described below and reports four-seed variability.
Main-paper Table~2 marks CRRL and NoMAD as noncausal and marks external neural-data
pretraining explicitly. BAT Encoder trial-map pretraining is task-state
supervision, distinct from the external neural-data pretraining label
used in the baseline table.

\begin{figure*}[t!]
\centering
\includegraphics[width=0.7\textwidth]{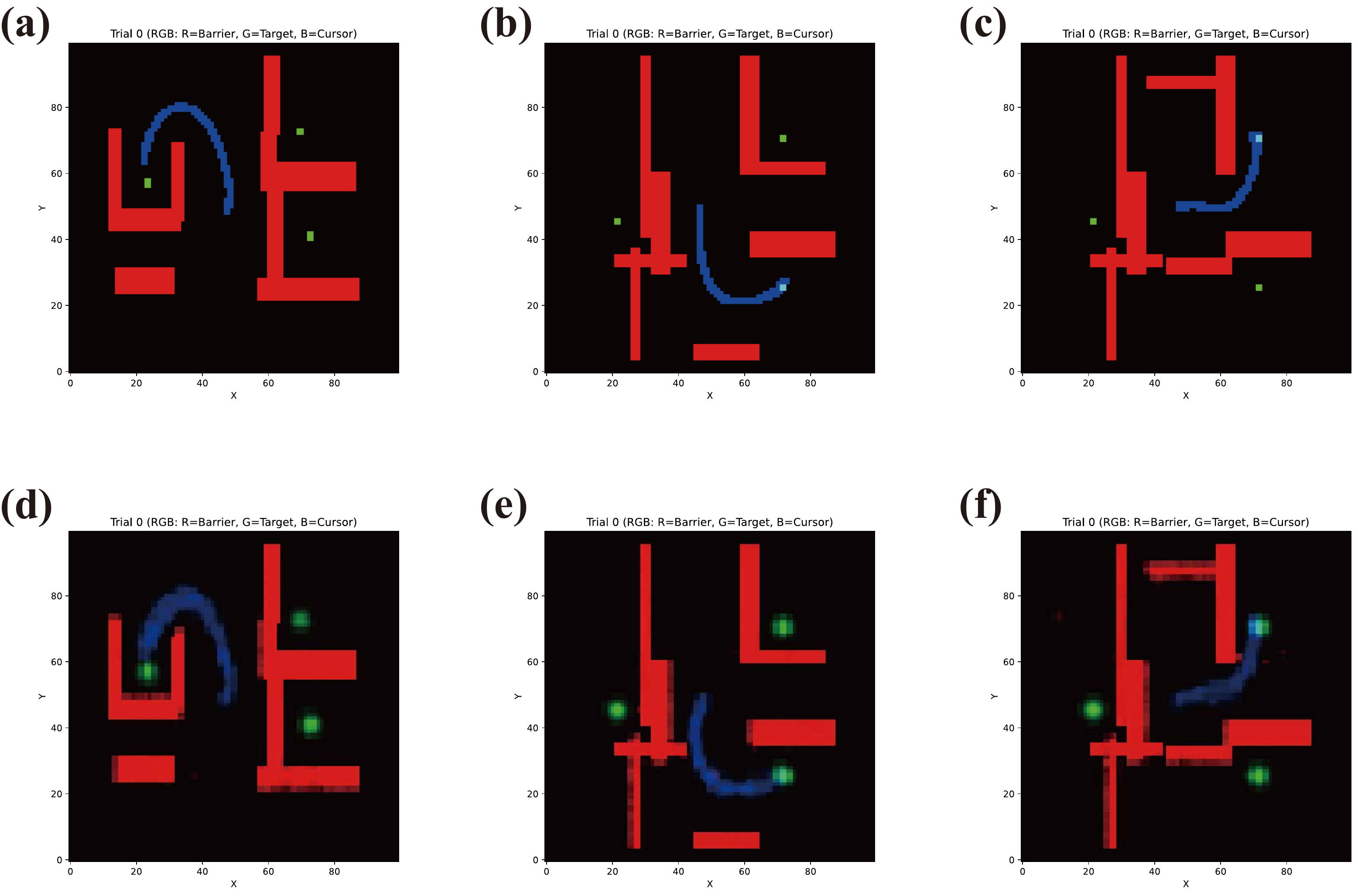}
\caption{Trial-map reconstruction across MAZE trials. Each column
shows a different trial. The top row is the ground-truth trial map and the
bottom row is the corresponding reconstruction. The reconstructed maps retain
the task geometry (barrier), available targets, and causal movement history across
distinct trial layouts.}
\label{fig:supp_maze_map}
\end{figure*}

\begin{figure*}[t!]
\centering
\includegraphics[width=0.8\textwidth]{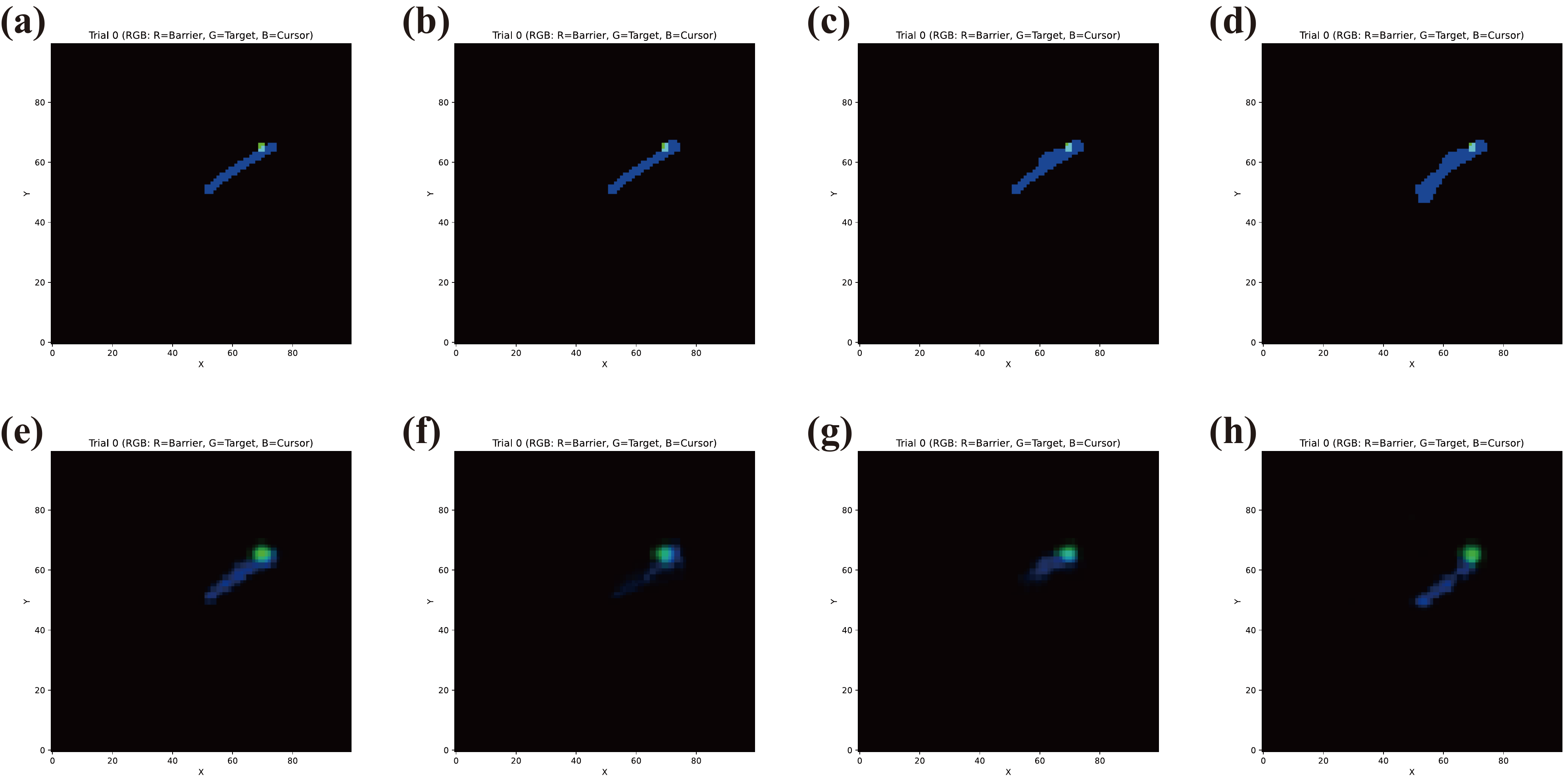}
\caption{Trial-map reconstruction over one CO trial on Monkey C.
Columns follow the trial chronologically from reach to hold, preparation for
return, and return. The top row is the ground truth and the bottom row is the
reconstruction, showing the progressively updated causal trajectory within a
fixed task configuration.}
\label{fig:supp_co_map}
\end{figure*}

\begin{figure*}[t!]
\centering
\includegraphics[width=0.7\textwidth]{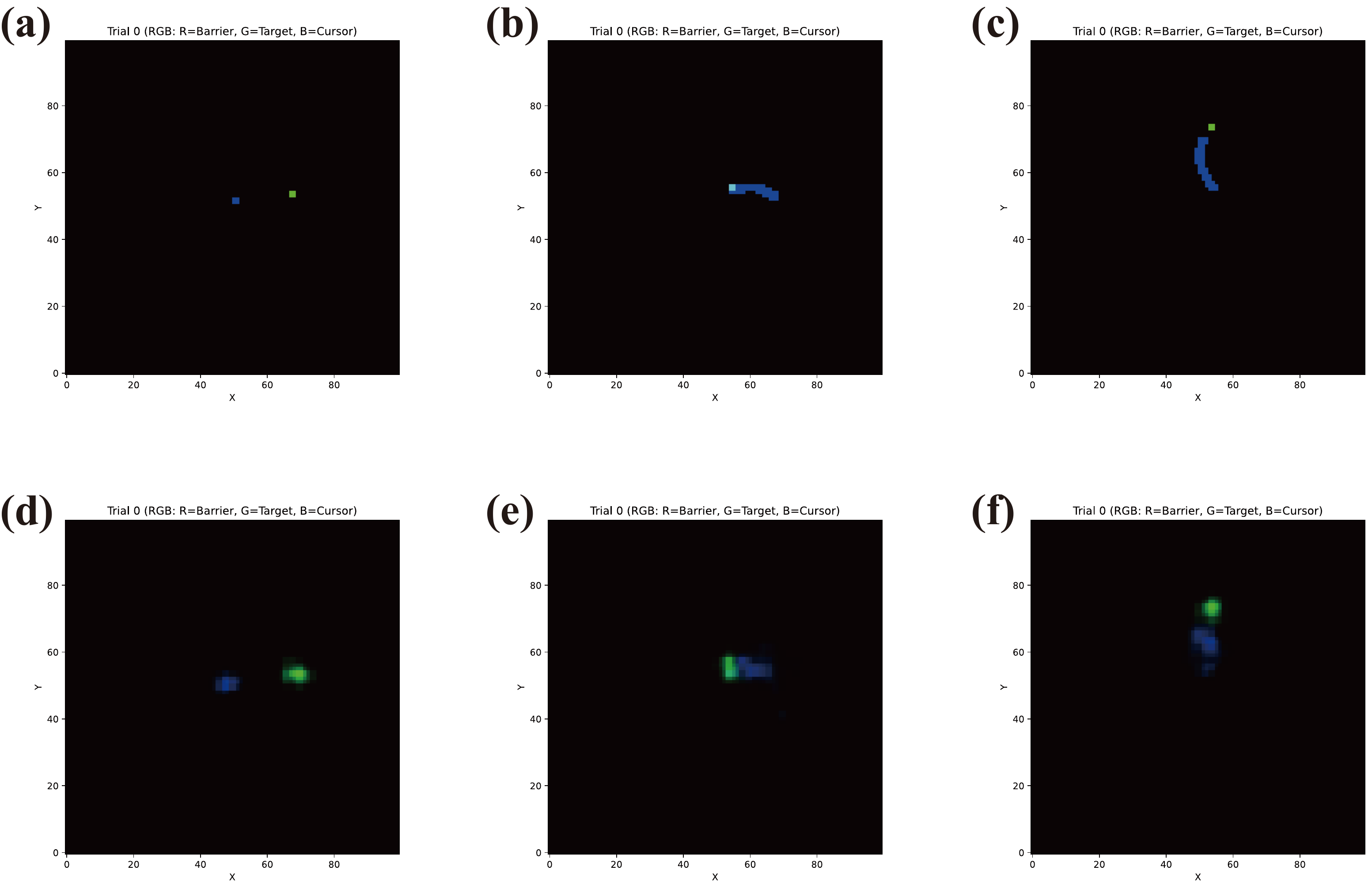}
\caption{Trial-map reconstruction over one RTT trial on Monkey T.
Columns show the successive appearance of three targets within the same trial.
The top row is the ground truth and the bottom row is the corresponding
reconstruction. BAT Encoder updates its task-state representation as the task
prompt changes while preserving the trial's spatial reference frame.}
\label{fig:supp_rtt_map}
\end{figure*}

\subsection{NoMAD Cross-Session Configuration}

NoMAD~\citep{karpowiczStabilizingBraincomputerInterfaces2025} follows its
public LFADS-based neural-alignment pipeline. We model neural activity using
\(4\,\mathrm{ms}\) bins. For each held-out session, the earliest \(15\%\)
of trials are reserved exclusively for target-domain calibration
(\(10\%\) alignment training and \(5\%\) alignment validation), and the
remaining \(85\%\) are used only for final evaluation. We report NoMAD
performance after target-domain alignment as the mean and standard deviation
over four seeds.

In its original setting, NoMAD performs noncausal inference over complete
trial sequences and therefore does not provide the causal step-wise
interface required by our BAT plug-in protocol. We report it separately as
a noncausal cross-session alignment baseline; BAT plug-in experiments cover
only decoders with causal step-wise inference.

\subsection{Unified Cross-Session Plug-In Protocol}

For each of the four plug-in backbones, the Base model is trained on the
training splits of held-in sessions, and its checkpoint is selected by
held-in validation performance. Held-out sessions are excluded from
training, model selection, and adaptation. Each Base follows the
recommended architecture and training procedure of the corresponding method
and is evaluated with four seeds. For the same backbone and seed, Control
and \(+\)BAT are initialized from the identical Base checkpoint, use the
same held-in data and optimization settings, and are both retrained for 60
epochs. Both use the same causal closed-loop procedure: the position state
is obtained by integrating historical predicted velocities and is written
to the BAT history at the next time step. Neither training nor inference
accesses current or future ground-truth positions.

For Spikachu, RAT SNN, and AEGRU, both the pretrained neural backbone and the
BAT Encoder are frozen; only the feedback projection, learnable gate
\(\alpha\), and velocity readout are trained. Control uses the same
trainable scope but sets BAT feedback to zero, thereby controlling for
additional training and closed-loop recurrence. Because bigRSNN has a flat
input--hidden--readout architecture and injects feedback directly into its
recurrent hidden representation, both Control and \(+\)BAT update the full
decoder; \(+\)BAT additionally trains the feedback projection, while the
BAT Encoder remains frozen.

\subsection{Backbone-Specific BAT Integration}

Let \(\mathbf f_t^{\mathrm{BAT}}=E_{\mathrm{BAT}}(\mathbf s_t)\) denote
the causal task state produced by the frozen BAT Encoder. The injection
forms for the four backbones can be written uniformly as
\begin{align}
\text{Spikachu:}\quad
\widetilde{\mathbf z}_t
&=\mathbf z_t+\alpha_{\mathrm{spk}}\mathbf P_{\mathrm{spk}}
\mathbf f_t^{\mathrm{BAT}},\\
\text{AEGRU:}\quad
\widetilde{\mathbf z}_t
&=\mathbf z_t+\alpha_{\mathrm{ae}}\mathbf P_{\mathrm{ae}}
\mathbf f_t^{\mathrm{BAT}},\\
\text{bigRSNN:}\quad
\widetilde{\mathbf h}_t
&=\mathbf h_t+\mathbf P_{\mathrm{rsnn}}
\mathbf f_t^{\mathrm{BAT}},\\
\text{RAT SNN:}\quad
\widetilde{\mathbf Q}_t
&=\mathbf Q_t^{\mathrm{neural}}
+\alpha_{Q}\mathbf P_{Q}\mathbf f_t^{\mathrm{BAT}},\\
\mathbf K_t,\mathbf V_t
&=E_{K,V}(\mathbf x_t).
\end{align}
Spikachu injects BAT at the output of its CausalHomogenizer; AEGRU uses
residual fusion in the GRU neural latent space; bigRSNN inserts BAT between
the recurrent hidden representation and the readout; and RAT SNN uses BAT
to modify the attention query while retaining the key and value generated
from neural activity. These locations span attention, recurrent latent, and
pre-readout hidden representations, demonstrating that the same BAT state
can serve as a lightweight conditioning interface across ANN and SNN
decoders without altering their primary neural-representation pathways.

\section{Qualitative Trial-Map Reconstruction Across Tasks}
\label{sec:trial_map_reconstruction}
The pretrained BAT state integrates task geometry, target state, and causal
movement history into a recursively updated spatial representation. Across
MAZE trials with distinct environment layouts and movement paths, this
representation retains the geometry and behavioral context required by the
current task (Fig.~\ref{fig:supp_maze_map}). Within a single CO trial, the
BAT state continuously accumulates movement history across reach, hold,
return preparation, and return without constructing separate
phase-specific representations (Fig.~\ref{fig:supp_co_map}). Within a
single RTT trial, the representation updates the active target as task cues
change while maintaining a consistent spatial reference frame
(Fig.~\ref{fig:supp_rtt_map}). Together, these results demonstrate that the
BAT Encoder compresses its static and dynamic branches into a compact
trial-state representation from which the downstream convolutional decoder
can reconstruct the current trial map.

\begin{table*}[t!]
\centering
\small
\setlength{\tabcolsep}{1.5pt}
\begin{tabular}{llccccccccc}
\toprule
& & \multicolumn{4}{c}{Monkey I} & \multicolumn{4}{c}{Monkey L} & \\
\cmidrule(lr){3-6}\cmidrule(lr){7-10}
Metric & Model & Indy-01 & Indy-02 & Indy-03 & I Avg. & Loco-01 & Loco-02 & Loco-03 & L Avg. & All Avg. \\
\midrule
\multirow{2}{*}{Velocity}
& Neural-only
& 77.49\(\pm\)0.49 & 61.84\(\pm\)0.76 & 74.38\(\pm\)1.17 & 71.24\(\pm\)0.52
& 68.35\(\pm\)0.84 & 62.56\(\pm\)2.04 & 71.43\(\pm\)0.46 & 67.45\(\pm\)0.96
& 69.34\(\pm\)0.26 \\
& Neural BAT
& \textbf{80.42\(\pm\)0.34} & \textbf{77.99\(\pm\)0.09} & \textbf{82.33\(\pm\)0.56} & \textbf{80.25\(\pm\)0.31}
& \textbf{75.08\(\pm\)1.30} & \textbf{66.05\(\pm\)1.78} & \textbf{76.87\(\pm\)0.26} & \textbf{72.67\(\pm\)0.72}
& \textbf{76.46\(\pm\)0.41} \\
\midrule
\multirow{2}{*}{Position}
& Neural-only
& 61.42\(\pm\)2.54 & 51.46\(\pm\)1.53 & 67.87\(\pm\)1.39 & 60.25\(\pm\)0.79
& 39.16\(\pm\)2.75 & 37.72\(\pm\)4.58 & 14.20\(\pm\)8.14 & 30.36\(\pm\)1.78
& 45.30\(\pm\)1.19 \\
& Neural BAT
& \textbf{67.16\(\pm\)1.37} & \textbf{91.19\(\pm\)0.17} & \textbf{92.57\(\pm\)0.37} & \textbf{83.64\(\pm\)0.37}
& \textbf{74.14\(\pm\)2.42} & \textbf{60.19\(\pm\)3.48} & \textbf{52.10\(\pm\)6.66} & \textbf{62.14\(\pm\)2.78}
& \textbf{72.89\(\pm\)1.45} \\
\bottomrule
\end{tabular}
\caption{Single-session \(R^2\times100\) on I and L (mean\(\pm\)s.d.,
four matched seeds). Independent LI readouts decode position on the
same splits. Velocity scores expand main-paper Table~1 by session.}
\label{tab:supp_single_session}
\end{table*}

\section{Per-Session Results for Monkeys I and L}
\label{sec:session_level_single_session}
The Monkey I and Monkey L aggregates in main-paper Table~1 comprise six
target sessions. Neural BAT improves velocity-decoding \(R^2\times100\) in all six,
raising the across-subject average from \(69.34\pm0.26\) to
\(76.46\pm0.41\)
(Table~\ref{tab:supp_single_session}). The gain spans all three
Indy sessions of Monkey I and all three Loco sessions of Monkey L,
demonstrating that task-state conditioning provides consistent
complementary information across distinct neural recordings and task
instances.

The independent position readout shows a larger gain. Mean position
\(R^2\times100\) across the six sessions increases from \(45.30\pm1.19\) to
\(72.89\pm1.45\), with session averages of \(83.64\) for Monkey I and
\(62.14\) for Monkey L
(Table~\ref{tab:supp_single_session}). The concurrent improvement
in position and velocity shows that the BAT state not only conditions
instantaneous kinematic estimates but also supports continuous trajectory
state estimation through explicit task geometry and causal history.

\begin{table*}[t]
\centering
\small
\setlength{\tabcolsep}{10pt}
\begin{tabular}{lcccc}
\toprule
Subject
& \(\widehat{\rho}_{\mathrm{pool}}\) mean\(\pm\)s.d.
& \(\max U_{0.95}^{\mathrm{pool}}\)
& \(\widehat{\rho}_{\mathrm{rel}}\) mean\(\pm\)s.d.
& Session-wise support \\
\midrule
Monkey C
& \(\mathbf{0.6867\pm0.0123}\)
& \(\mathbf{0.7942}\)
& \(\mathbf{0.7872\pm0.0230}\)
& \(\mathbf{32/32}\) \\
Monkey M
& \(\mathbf{0.7284\pm0.0292}\)
& \(\mathbf{0.8304}\)
& \(\mathbf{0.9187\pm0.0340}\)
& \(\mathbf{36/36}\) \\
\bottomrule
\end{tabular}
\caption{Cross-subject contraction of held-out perturbations in actual
attention queries. Values are mean\(\pm\)s.d. across four independently
trained, matched seed pairs. \(\max U_{0.95}^{\mathrm{pool}}\) is the largest
one-sided 95\% pooled-bootstrap upper bound across the four seeds, and
\(\widehat{\rho}_{\mathrm{rel}}\) is the query-energy-normalized ratio.
Session-wise support counts held-out session--seed comparisons satisfying both
\(\rho_o<1\) and \(U_{0.95}(\rho_o)<1\). All \(68/68\) comparisons across the
two subjects satisfy both criteria.}
\label{tab:supp_query_stability}
\end{table*}

\begin{figure*}[t!]
\centering
\includegraphics[width=0.9\textwidth]
{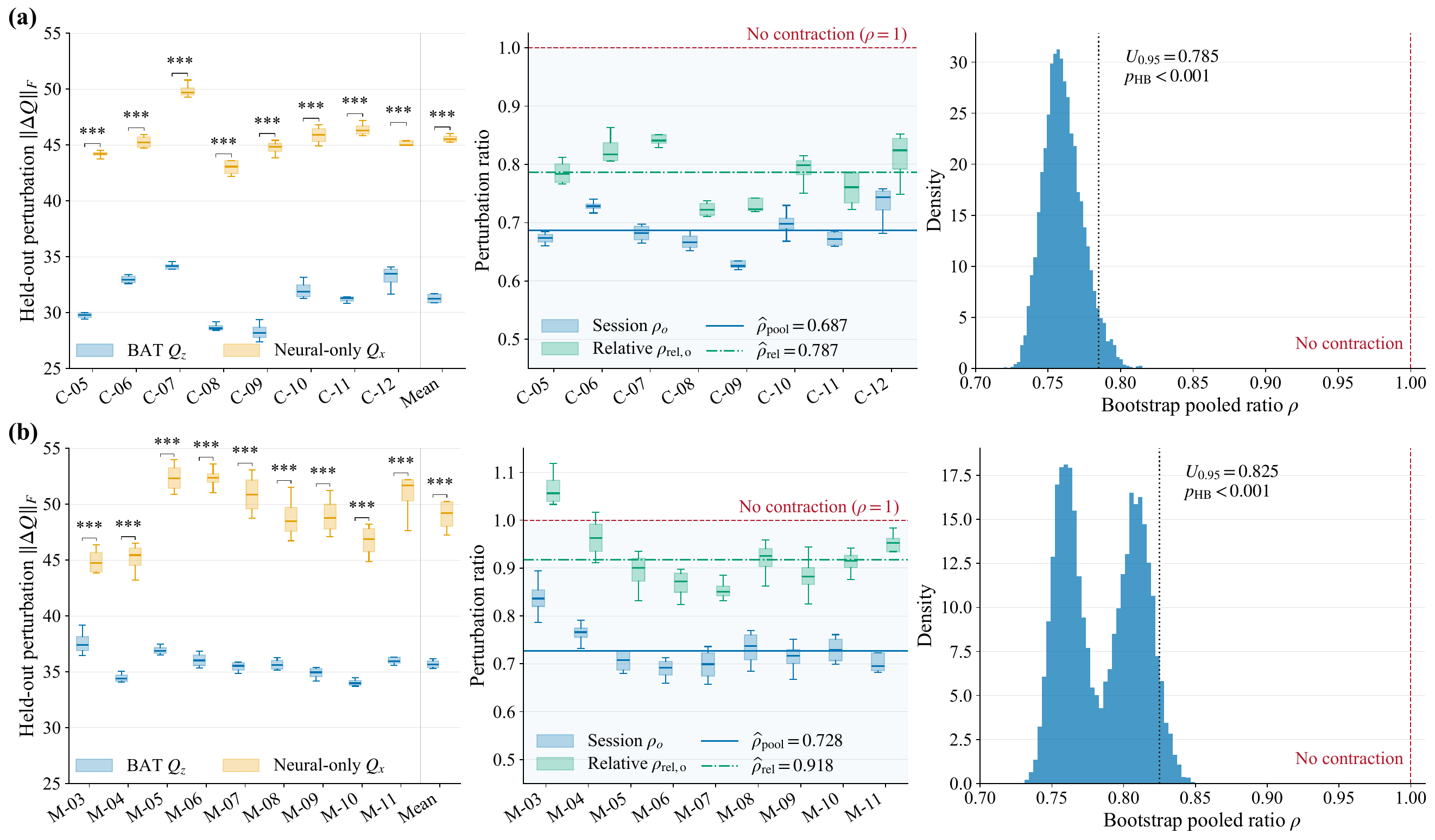}
\caption{Consistent contraction of actual attention queries across
held-out sessions.
(a) Monkey C. (b) Monkey M. The left column compares the session-wise
perturbation magnitudes of Neural BAT and neural-only relative to their
respective held-in templates; box plots summarize four matched seeds. The
middle column reports the raw ratio \(\rho_o\) and the energy-normalized ratio
\(\rho_{\mathrm{rel},o}\), with horizontal lines denoting their corresponding
pooled estimates and the red dashed line marking the no-contraction boundary
\(\rho=1\). The right column shows an equally weighted mixture of the paired,
stratified pooled-bootstrap samples from the four seeds. The dotted line marks
the one-sided 95\% upper bound of the mixture, while the axis explicitly
shows the \(\rho=1\) boundary. Significance markers use the most conservative
one-sided bootstrap tail probability across the four seeds:
\(*p<0.05\), \(**p<0.01\), and \(***p<0.001\).}
\label{fig:supp_query_session_contraction}
\end{figure*}

\section{Held-out Perturbation Test of Actual Attention Queries}
\label{sec:supp_query_stability}

A key structural advantage of Neural BAT is that it generates queries from
states aligned with a consistent task coordinate system, thereby replacing the
direct drift pathway through which neural-only attention derives queries from
current neural activity. To close this mechanism--evidence loop, we measure the
queries actually used by attention in the full closed-loop model and test
\suppedit{whether the empirical contraction criterion in
Eq.~\eqref{eq:supp_query_session_contraction} holds across held-out sessions
and independently trained seeds.} Here,
\(\mathbf Q_z\) contains both static task geometry and the dynamic state formed
from previous predictions. The resulting test therefore characterizes the
complete query behavior of Neural BAT during actual closed-loop inference.

\paragraph{Matched measurement of actual queries.}
We directly measure the query sequences used for attention-based evidence
aggregation, rather than substituting their input representations or other
proxy variables. We denote the neural-activity-derived query of the neural-only
model by \(\mathbf Q_x\), and the causal-task-state-derived query of Neural BAT
by \(\mathbf Q_z\). The two models are compared on the same trials, target
conditions, and normalized trial phases, thereby isolating cross-session
changes in their respective query spaces. For Monkey C, C-01--C-04 define the
held-in domain and C-05--C-12 are used for held-out evaluation. For Monkey M,
M-01--M-02 define the held-in domain and M-03--M-11 are used for held-out
evaluation. For each subject, let \(H\) and \(O\) denote the sets of
held-in and held-out sessions, respectively, and let \(\mathcal C\) denote
the set of target conditions shared across all sessions. We match query
means by target condition and normalized trial phase across these sessions.

Let \(\bar{\mathbf Q}_{m,s,c}\) denote the trial-averaged query of model
\(m\in\{\mathrm{BAT},\mathrm{neural}\}\) in session \(s\) and condition \(c\).
For each subject, we construct a held-in template by equally averaging the
session--condition means:
\begin{equation}
\label{eq:supp_query_heldin_template}
\boldsymbol{\mu}^{\mathrm{HI}}_{m,c}
=
\frac{1}{|H|}
\sum_{h\in H}
\bar{\mathbf Q}_{m,h,c}.
\end{equation}
The query perturbation of held-out session \(o\) under condition \(c\) is then
defined as
\begin{equation}
\label{eq:supp_query_heldout_delta}
\Delta\mathbf Q_{m,o,c}
=
\bar{\mathbf Q}_{m,o,c}
-
\boldsymbol{\mu}^{\mathrm{HI}}_{m,c}.
\end{equation}
This session-balanced template assigns equal weight to every held-in session.

\paragraph{Session-wise contraction.}
\suppedit{To compute the displacement in held-out session \(o\), we
stack the query differences over its matched conditions:}
\begin{equation}
\label{eq:supp_query_session_tensor}
\Delta\boldsymbol{\mathcal Q}_{m,o}
=
\operatorname{stack}_{c\in\mathcal C}
\left(
\Delta\mathbf Q_{m,o,c}
\right),
\end{equation}
and define
\begin{equation}
\label{eq:supp_query_session_ratio}
\begin{aligned}
D_{m,o}
&=
\|\Delta\boldsymbol{\mathcal Q}_{m,o}\|_F \\
&=
\left(
\sum_{c\in\mathcal C}
\|\Delta\mathbf Q_{m,o,c}\|_F^2
\right)^{1/2}, \\
\rho_o
&=
\frac{D_{\mathrm{BAT},o}}
     {D_{\mathrm{neural},o}}.
\end{aligned}
\end{equation}
The direct empirical criterion for consistent cross-session contraction is
therefore
\begin{equation}
\label{eq:supp_query_session_contraction}
\forall o\in O,\qquad \rho_o<1.
\end{equation}
This definition does not subtract elements across two independently learned
query spaces. Instead, it compares each model's displacement from its own
held-in template to the same held-out session.

Beyond the session-wise criterion, we aggregate all held-out sessions to
quantify the overall contraction magnitude:
\begin{equation}
\label{eq:supp_query_pooled_norm}
D_m
=
\left(
\sum_{o\in O}D_{m,o}^2
\right)^{1/2},
\qquad
\widehat{\rho}_{\mathrm{pool}}
=
\frac{D_{\mathrm{BAT}}}{D_{\mathrm{neural}}}.
\end{equation}
Here, \(\widehat{\rho}_{\mathrm{pool}}\) quantifies the overall effect size,
whereas Eq.~\eqref{eq:supp_query_session_contraction} evaluates its consistency
across individual sessions.

To verify that the conclusion does not depend on the overall query-energy
scales of the two models, we further define the session-wise normalization
scale and the corresponding ratio:
\begin{align}
\label{eq:supp_query_relative_rho}
E_{m,o}^2
&=
\frac{1}{2}
\sum_{c\in\mathcal C}
\left(
\|\boldsymbol{\mu}^{\mathrm{HI}}_{m,c}\|_F^2
+
\|\bar{\mathbf Q}_{m,o,c}\|_F^2
\right),\\
\rho_{\mathrm{rel},o}
&=
\frac{D_{\mathrm{BAT},o}/E_{\mathrm{BAT},o}}
     {D_{\mathrm{neural},o}/E_{\mathrm{neural},o}},\\
E_m^2
&=
\sum_{o\in O}E_{m,o}^2,\\
\widehat{\rho}_{\mathrm{rel}}
&=
\frac{D_{\mathrm{BAT}}/E_{\mathrm{BAT}}}
     {D_{\mathrm{neural}}/E_{\mathrm{neural}}}.
\end{align}

\paragraph{Paired, stratified statistical test.}
We use 2,000 paired, stratified bootstrap replicates. Trials are resampled
with replacement within each session--condition stratum, using identical trial
indices for Neural BAT and neural-only. The equally weighted held-in template
is recomputed in every replicate. For the session-wise analysis, we calculate
the one-sided 95\% bootstrap upper bound \(U_{0.95}(\rho_o)\) separately for
each \(\rho_o\). For the pooled analysis, held-out sessions are additionally
resampled with replacement. Consistent cross-session support requires
\begin{equation}
\label{eq:supp_query_decision_rule}
\forall o\in O,\qquad
\rho_o<1
\quad\text{and}\quad
U_{0.95}(\rho_o)<1.
\end{equation}

\paragraph{Consistent contraction across subjects, seeds, and sessions.}
The strongest evidence is provided by the session-wise results in
Fig.~\ref{fig:supp_query_session_contraction}. The eight held-out sessions of
Monkey C produce \(32/32\) comparisons across four seeds, and the nine held-out
sessions of Monkey M produce \(36/36\) comparisons. All 68 session--seed
comparisons satisfy \(\rho_o<1\), and every corresponding one-sided bootstrap
upper bound is also below 1. \suppedit{Thus, the raw query displacement
satisfies Eq.~\eqref{eq:supp_query_session_contraction} on each of the tested
held-out session--seed pairs.}

The pooled results further quantify the magnitude of this consistent
advantage. For Monkey C,
\(\widehat{\rho}_{\mathrm{pool}}=0.6867\pm0.0123\), corresponding to an average
\(31.3\%\) reduction in complete-query perturbation. For Monkey M,
\(\widehat{\rho}_{\mathrm{pool}}=0.7284\pm0.0292\), corresponding to a
\(27.2\%\) reduction. All eight subject--seed pooled ratios lie between
\(0.6711\) and \(0.7588\). The largest one-sided 95\% pooled-bootstrap upper
bound is \(0.8304\), which still corresponds to at least a \(17.0\%\)
contraction in query perturbation. The bootstrap tail probability is below
\(5\times10^{-4}\) in all eight pooled tests. The bimodality in the rightmost
distribution of Fig.~\ref{fig:supp_query_session_contraction}(b) arises from
differences among the centers of the seed-specific pooled-bootstrap
distributions rather than two distinct categories of held-out drift; both
modes and all seed-wise one-sided 95\% upper bounds remain below \(\rho=1\), so
training initialization changes the contraction magnitude but not its
direction.

\suppedit{After energy normalization,
\(\widehat{\rho}_{\mathrm{rel}}=0.7872\pm0.0230\) for Monkey C and
\(0.9187\pm0.0340\) for Monkey M, with all eight subject--seed pooled estimates
below 1. These point estimates describe smaller displacements relative to
each model's own held-in query geometry. In the follow-up resampling
diagnostic, the energy-normalized interval for Monkey M crossed 1.
Taken together with Eq.~\eqref{eq:bat_attention_perturbation}, the matched
comparisons quantify the size of the query displacement on these
recordings. The attention sensitivity and recurrent dynamics also
affect how that displacement influences decoder output.}

\begin{suppaddition}
\subsection{Readout from Actual Spiking Queries}
\label{sec:supp_query_probe}

We froze the decoder and recorded the task encoder's spikes during
autoregressive inference. The recorded spikes were identical to the queries
entering cross-attention. For each of four matched seeds, ridge probes
were fitted and selected using held-in training and validation trials
(C-01--04 and M-01--02), then evaluated on C-05--12 and M-03--11.
We probed the two-dimensional active target and the feedback position
actually supplied to the model. Features were either the current query
or the causal mean over the current and preceding bins in a 36-step
window (\(144\,\mathrm{ms}\)). This averaging is part of the probe
measurement. The decoder continues to use its native query.

\begin{table}[t]
\centering
\small
\setlength{\tabcolsep}{4pt}
\color{suppadded}
\begin{tabular}{llcc}
\toprule
Probe target & Query features & Monkey C & Monkey M \\
\midrule
Active target & Single step & 0.565 & 0.630 \\
Active target & 36-step mean & 0.979 & 0.979 \\
Feedback position & Single step & 0.714 & 0.672 \\
Feedback position & 36-step mean & 0.972 & 0.962 \\
\bottomrule
\end{tabular}
\captionsetup{font=suppadded}
\caption{Held-out linear-probe \(R^2\) for Neural BAT.
Feedback position refers to the input to the recurrent task state.}
\label{tab:supp_query_probe}
\end{table}

The single-step results show that the spiking query preserves information
about the active target. Temporal averaging improves the readout of
feedback position (Table~\ref{tab:supp_query_probe}). For Monkey M, a
diagnostic shuffle that permuted feedback trajectories among same-target
trials yielded mean feedback-position \(R^2\) of 0.677 for single-step
features and 0.823 for averaged features across 100 permutations.
The corresponding observed values were 0.672 and 0.962. Shared target
and movement phase can therefore account for much of the single-step
readout in Monkey M, while the averaged feature retains additional
information about the supplied feedback state.

\subsection{Effect of Target-Matched Query Replacement}
\label{sec:supp_query_swap}

In each held-out trial, we replaced the attention query with the
model's own query (replay control), a query from a same-target held-in
trial, or one from a different-target held-in trial. Each held-out
trial used three fixed donor pairings aligned by elapsed trial time;
the model resumed its own query when the donor ended. The replacement
was confined to the attention input. The fusion branch continued to
receive the query generated by the current run, and position feedback
continued to use that run's predictions.

\begin{table}[t]
\centering
\small
\setlength{\tabcolsep}{4pt}
\color{suppadded}
\begin{tabular}{lcc}
\toprule
Position \(R^2\) loss & Monkey C & Monkey M \\
\midrule
Own-query replay & 0 & 0 \\
Same-target replacement & \(-0.014\) & \(-0.005\) \\
Different-target replacement & 0.071 & 0.031 \\
Different minus same & 0.085 & 0.036 \\
Paired 95\% CI & \([0.065,0.112]\) & \([0.025,0.048]\) \\
\bottomrule
\end{tabular}
\captionsetup{font=suppadded}
\caption{Position \(R^2\) loss under query replacement
on C-05--12 and M-03--11. Loss is the unmodified rollout's \(R^2\)
minus the replacement rollout's \(R^2\). Negative values indicate improved
decoding after replacement. The paired interval compares the two
replacement conditions directly.}
\label{tab:supp_query_swap}
\end{table}

Different-target queries incurred a larger position-decoding loss than
same-target queries on both animals (Table~\ref{tab:supp_query_swap}).
Together with the probe, this controlled replacement shows that the
query carries task information that matters to decoder output.
\end{suppaddition}

\begin{table*}[t!]
\centering
\small
\setlength{\tabcolsep}{1.5pt}
\begin{tabular}{llccccccccc}
\toprule
& & \multicolumn{5}{c}{Monkey C} & \multicolumn{3}{c}{Monkey M} & \\
\cmidrule(lr){3-7}\cmidrule(lr){8-10}
Metric & Model & C-01 & C-02 & C-03 & C-04 & C Avg.
& M-01 & M-02 & M Avg. & All Avg. \\
\midrule
\multirow{2}{*}{Velocity}
& Neural-only & 92.01$\pm$0.68 & 92.74$\pm$0.35 & 90.03$\pm$0.68
& 91.62$\pm$0.38 & 91.60$\pm$0.36
& \textbf{82.81$\pm$1.20} & \textbf{89.06$\pm$0.96}
& \textbf{85.93$\pm$1.03} & 88.77$\pm$0.62 \\
& Neural BAT  & \textbf{92.39$\pm$0.24} & \textbf{93.49$\pm$0.24}
& \textbf{91.61$\pm$0.37} & \textbf{92.18$\pm$0.44}
& \textbf{92.42$\pm$0.14} & 82.46$\pm$2.58 & 88.96$\pm$0.80
& 85.71$\pm$1.66 & \textbf{89.06$\pm$0.79} \\
\midrule
\multirow{2}{*}{Position}
& Neural-only & 94.97$\pm$0.50 & 93.54$\pm$0.58 & 90.63$\pm$1.12
& 94.31$\pm$0.15 & 93.36$\pm$0.48 & 85.51$\pm$0.75
& 91.39$\pm$0.35 & 88.45$\pm$0.51 & 90.91$\pm$0.13 \\
& Neural BAT  & \textbf{97.43$\pm$0.16} & \textbf{96.76$\pm$0.41}
& \textbf{95.74$\pm$0.21} & \textbf{96.82$\pm$0.40}
& \textbf{96.69$\pm$0.21} & \textbf{94.03$\pm$0.33}
& \textbf{93.76$\pm$0.70} & \textbf{93.90$\pm$0.49}
& \textbf{95.29$\pm$0.29} \\
\bottomrule
\end{tabular}
\caption{Session-level held-in decoding on Monkeys C and M. Values are
$R^2\times100$ (mean$\pm$s.d. over four seeds). C-01--C-04 and M-01--M-02
are held-in sessions. Each Avg. column is computed by first averaging the
held-in sessions within each seed and then summarizing across the four seeds.
All Avg. further averages C Avg. and M Avg. within each seed, assigning equal
weight to the two subjects.}
\label{tab:supp_cross_session_heldin}
\end{table*}

\begin{table*}[t!]
\centering
\small
\textbf{(a) Monkey C}\\
{\setlength{\tabcolsep}{1.5pt}
\begin{tabular}{@{}llccccccccc@{}}
\toprule
Metric & Model & C-05 & C-06 & C-07 & C-08 & C-09 & C-10 & C-11 & C-12 & Avg. \\
\midrule
\multirow{2}{*}{Velocity}
& Neural-only & 69.18$\pm$3.18 & 66.90$\pm$1.87 & 50.93$\pm$3.96 & 62.20$\pm$6.12 & 41.32$\pm$2.47 & 48.82$\pm$6.95 & 55.32$\pm$6.59 & 16.49$\pm$6.53 & 51.40$\pm$4.04 \\
& Neural BAT  & \textbf{83.12$\pm$2.19} & \textbf{82.24$\pm$2.16} & \textbf{64.07$\pm$2.53} & \textbf{69.03$\pm$1.61} & \textbf{57.08$\pm$5.04} & \textbf{61.85$\pm$3.49} & \textbf{70.72$\pm$4.35} & \textbf{44.28$\pm$4.15} & \textbf{66.55$\pm$2.06} \\
\midrule
\multirow{2}{*}{Position}
& Neural-only & 51.58$\pm$5.30 & 67.27$\pm$2.46 & 42.43$\pm$3.84 & 60.78$\pm$8.21 & 47.98$\pm$7.04 & 41.36$\pm$15.27 & 48.74$\pm$5.25 & \(-7.87{\pm}13.32\) & 44.03$\pm$5.41 \\
& Neural BAT  & \textbf{86.79$\pm$4.85} & \textbf{89.83$\pm$1.25} & \textbf{61.13$\pm$1.88} & \textbf{85.15$\pm$1.32} & \textbf{74.48$\pm$7.45} & \textbf{73.29$\pm$4.75} & \textbf{79.49$\pm$3.73} & \textbf{50.83$\pm$8.14} & \textbf{75.12$\pm$2.05} \\
\bottomrule
\end{tabular}}

\textbf{(b) Monkey M}\\
{\setlength{\tabcolsep}{2pt}
\begin{tabular}{llcccc}
\toprule
Metric & Model & M-03 & M-04 & M-05 & M-06 \\
\midrule
\multirow{2}{*}{Velocity}
& Neural-only & 37.39$\pm$9.17 & 59.98$\pm$3.34 & 26.83$\pm$7.07 & 31.98$\pm$6.89 \\
& Neural BAT  & \textbf{53.03$\pm$8.17} & \textbf{77.54$\pm$4.00} & \textbf{60.70$\pm$6.20} & \textbf{57.61$\pm$7.94} \\
\midrule
\multirow{2}{*}{Position}
& Neural-only & 39.89$\pm$8.36 & 63.61$\pm$1.04 & 48.45$\pm$8.08 & 48.86$\pm$14.26 \\
& Neural BAT  & \textbf{54.11$\pm$17.06} & \textbf{80.56$\pm$6.16} & \textbf{80.57$\pm$3.38} & \textbf{78.57$\pm$6.50} \\
\bottomrule
\end{tabular}}

{\setlength{\tabcolsep}{2pt}
\begin{tabular}{llcccccc}
\toprule
Metric & Model & M-07 & M-08 & M-09 & M-10 & M-11 & Avg. \\
\midrule
\multirow{2}{*}{Velocity}
& Neural-only & 59.00$\pm$5.60 & 43.63$\pm$1.87 & 39.34$\pm$15.03 & 52.78$\pm$3.64 & \(-25.59{\pm}37.30\) & 36.15$\pm$5.42 \\
& Neural BAT  & \textbf{65.79$\pm$3.35} & \textbf{56.42$\pm$2.33} & \textbf{57.36$\pm$7.13} & \textbf{63.24$\pm$4.32} & \textbf{28.36$\pm$7.10} & \textbf{57.78$\pm$2.50} \\
\midrule
\multirow{2}{*}{Position}
& Neural-only & 77.46$\pm$2.78 & 72.28$\pm$2.01 & 62.01$\pm$3.14 & 71.33$\pm$4.62 & 45.30$\pm$3.57 & 58.80$\pm$4.07 \\
& Neural BAT  & \textbf{90.53$\pm$1.29} & \textbf{84.78$\pm$2.08} & \textbf{72.22$\pm$7.85} & \textbf{79.59$\pm$2.53} & \textbf{70.45$\pm$1.86} & \textbf{76.82$\pm$2.74} \\
\bottomrule
\end{tabular}}
\caption{Session-level held-out decoding on Monkeys C and M. Values are
$R^2\times100$ (mean$\pm$s.d. over four seeds). C-05--C-12 and M-03--M-11
are held-out sessions.}
\label{tab:supp_cross_session_heldout}
\end{table*}

\section{Cross-Session Decoding Across Subjects}
\label{sec:session_level_cross_session}

\textbf{Consistency across sessions.}
Neural BAT improves both velocity and position decoding in every held-out
CO session of Monkey C and Monkey M, demonstrating that the cross-session
gains in the main paper are not driven by a small subset of sessions
(main-paper Fig.~3; Tables~\ref{tab:supp_cross_session_heldin}--
\ref{tab:supp_cross_session_heldout}). For Monkey C, the held-out mean
velocity and position scores increase from 51.40 and 44.03 to 66.55 and
75.12, respectively. For Monkey M, they increase from 36.15 and 58.80 to
57.78 and 76.82.

\textbf{Position-state estimation.}
Position decoding improves in every held-out session for both monkeys, with
mean held-out gains of 31.09 and 18.02 \(R^2\times100\) points for Monkeys C
and M, respectively. The position output is evaluated through an
independent LI readout and is also used to update the dynamic BAT state at
subsequent time steps. The consistent position gain therefore indicates
that the task-space semantics retained by BAT support stable recurrent-state
updates in addition to improving instantaneous velocity estimates. This
result directly connects the spatial representation learned through
trial-map reconstruction to continuous movement-state estimation.

\textbf{Stable gains under pronounced neural drift.}
BAT conditioning retains a clear advantage in sessions where neural-only
decoding is most affected. On C-12, velocity and position increase from
16.49 and \(-7.87\) to 44.28 and 50.83, respectively; on M-11, they
increase from \(-25.59\) and 45.30 to 28.36 and 70.45. Task state thus
provides a stable task-space reference for neural evidence that changes over
recording days, allowing the decoder to preserve effective movement-state
estimation in the most challenging held-out sessions.

\textbf{Held-in and held-out performance.}
On held-in sessions, Neural BAT maintains comparable velocity performance
and further improves position decoding for both monkeys. More importantly,
the advantage persists consistently across all held-out sessions. Together
with the matched neural-only control, these results attribute the
cross-session gain to stable complementary information supplied by
task-state conditioning rather than isolated improvements on individual
sessions.

\subsection{Cross-Session Robustness on Monkeys T and I}

\begin{figure*}[t!]
\centering
\includegraphics[width=\textwidth]
{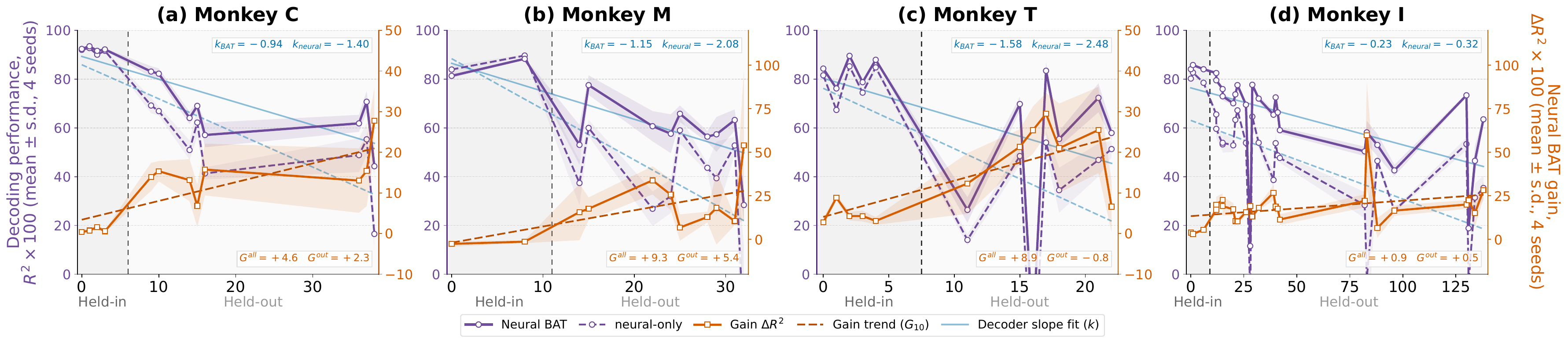}
\caption{Cross-session robustness across four subjects.
Panels (a--d) report session-wise velocity \(R^2\times100\) on Monkeys C,
M, T, and I, respectively (mean\(\pm\)s.d. over four seeds). Solid and
dashed blue curves denote Neural BAT and its matched neural-only control;
the orange curve is their paired gain. Vertical lines separate held-in and
held-out sessions. Linear fits and annotations report decoder slope \(k\)
and paired-gain slopes over all sessions (\(G^{\mathrm{all}}\)) and held-out
sessions (\(G^{\mathrm{out}}\)), with gain slopes expressed per 10 days.}
\label{fig:supp_cross_session_four_subjects}
\end{figure*}

Neural BAT also provides a clear held-out advantage on two additional
subjects. Mean velocity-decoding performance increases from
\(28.49\pm3.98\) to \(48.73\pm1.02\) for Monkey T and from
\(42.81\pm1.58\) to \(62.29\pm0.56\) for Monkey I, corresponding to gains
of 20.24 and 19.48 \(R^2\times100\) points. This consistency extends the
cross-session result established on Monkeys C and M to different recording
durations and task sequences
(Fig.~\ref{fig:supp_cross_session_four_subjects}).

\suppedit{Monkey T alternates between RTT and CO sessions, and recordings
from Monkey I span more than four months. Relative to the matched
neural-only control, the all-session decoder slope
for Monkey T becomes less negative, changing from \(-2.475\) to
\(-1.585\). For Monkey I it changes from \(-0.322\) to \(-0.234\).
Both subjects have positive \(G^{\mathrm{all}}\), reaching \(+8.90\) and
\(+0.89\) per 10 days, respectively (Fig.~\ref{fig:supp_cross_session_four_subjects}).
The mean held-out gains for T and I remain significant after Holm
correction across 12 tests (Table~\ref{tab:supp_session_inference}).
We interpret the slopes for these two animals as descriptive trends.}

\begin{figure*}[t!]
\centering
\includegraphics[width=\textwidth]
{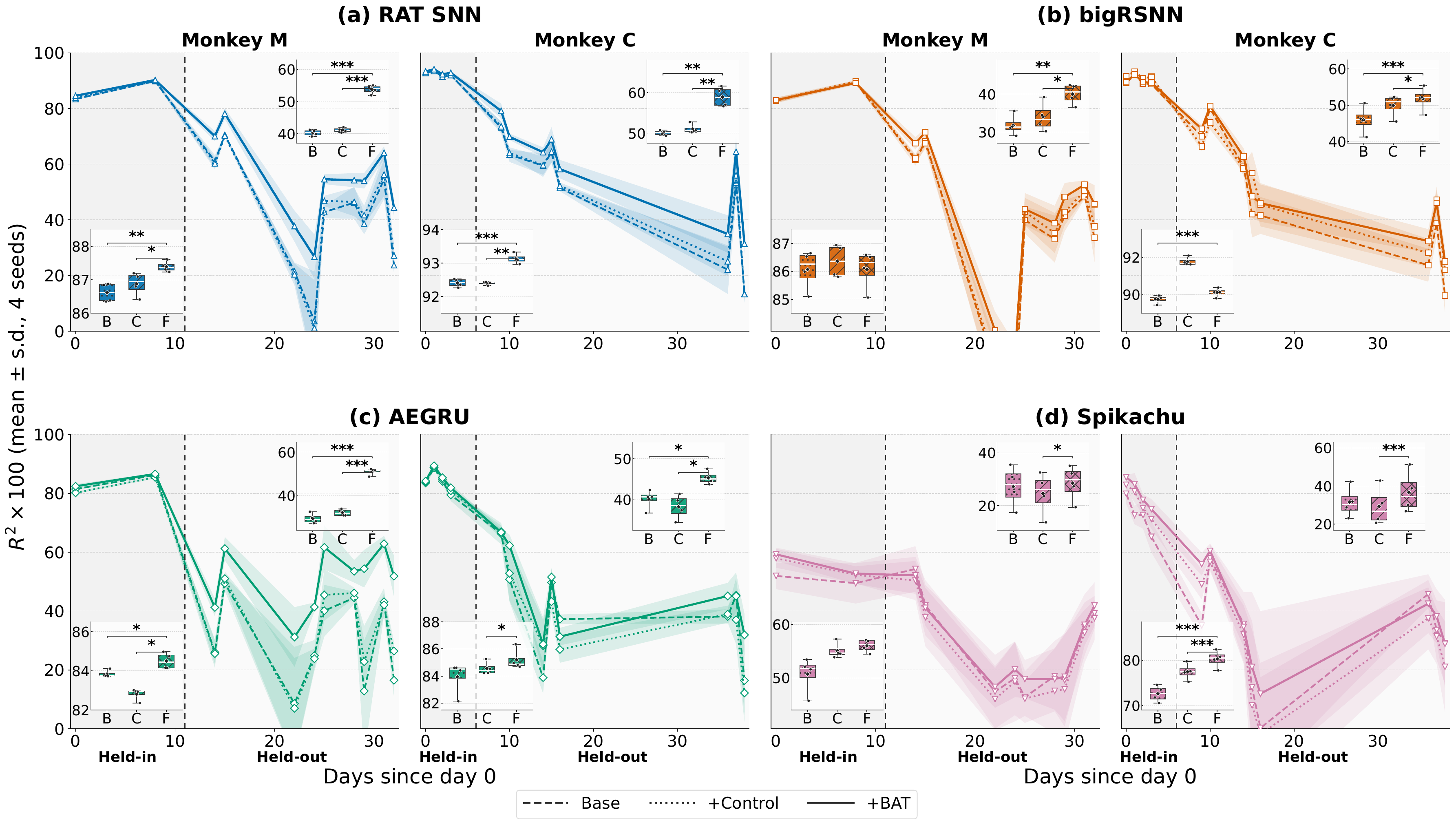}
\caption{Complete BAT Encoder plug-in results across decoders.
The four panels compare RAT SNN, bigRSNN, AEGRU, and Spikachu on Monkeys M
and C. Dashed, dotted, and solid curves denote Base (B), Control (C), and
\(+\)BAT (F), respectively; vertical lines separate held-in and held-out
sessions within each subject. Insets summarize seed-wise held-in and
held-out performance over four matched seeds.}
\label{fig:supp_complete_plugin_results}
\end{figure*}

\subsection{Complete BAT Encoder Plug-In Results Across Decoders}

Adding the BAT Encoder produces consistent held-out gains for all four
backbones on Monkeys C and M. \(+\)BAT outperforms both Base and Control in
all eight backbone--subject combinations, with improvements over Base
ranging from 1.28 to 21.48 \(R^2\times100\) points. This cross-model
consistency attributes the gains to transferable task-state conditioning
rather than a structural preference of a particular decoder
(Fig.~\ref{fig:supp_complete_plugin_results}).

The pretrained RAT SNN gains 8.82 and 13.50 points on Monkeys C and M,
respectively, showing that BAT complements neural-data pretraining. The
lightweight ANN AEGRU achieves the largest gain of 21.48 points on Monkey M.
The recurrent SNN bigRSNN gains 5.77 and 8.22 points on the two subjects,
while Spikachu gains 5.25 and 1.28 points. Together, these results establish
BAT transferability across ANN, recurrent-SNN, and hybrid-SNN backbones
(Fig.~\ref{fig:supp_complete_plugin_results}).

\begin{suppaddition}
\subsection{Paired Inference Across Recording Sessions}
\label{sec:supp_session_inference}

For each recording session, we computed the velocity \(R^2\times100\)
difference (Neural BAT minus neural-only) within each matched training
seed and averaged the four differences. The resulting session effect was
the unit of inference within each animal. We estimated the held-out mean
with an intercept-only regression, and estimated temporal slopes by
regressing the session effects on elapsed recording days. We used
heteroskedasticity- and autocorrelation-consistent Newey--West
standard errors with Bartlett weights, finite-sample correction, and
residual-degree-of-freedom \(t\) intervals. The lag in adjacent sessions
was \(\max\{1,\operatorname{round}(n^{1/3})-1\}\). We applied a single
two-sided Holm correction to 12 tests: the held-out mean, the all-session
slope, and the held-out slope for each of four animals. The confidence
intervals in Table~\ref{tab:supp_session_inference} are pointwise.

\begin{table}[t]
\centering
\small
\setlength{\tabcolsep}{4pt}
\color{suppadded}
\begin{tabular}{lcccr}
\toprule
Monkey & Positive & Mean & 95\% CI & Holm \(p\) \\
\midrule
C & \(8/8\) & 15.15 & \([10.13,20.17]\) & 0.00205 \\
M & \(9/9\) & 21.64 & \([11.09,32.18]\) & 0.01332 \\
T & \(7/7\) & 20.24 & \([12.92,27.55]\) & 0.00507 \\
I & \(23/23\) & 19.48 & \([15.83,23.14]\) & \(2.31\times10^{-9}\) \\
\bottomrule
\end{tabular}
\captionsetup{font=suppadded}
\caption{Within-animal inference for held-out
velocity gains (\(R^2\times100\) points). Residual degrees of freedom are
7, 8, 6, and 22 for C, M, T, and I, respectively.}
\label{tab:supp_session_inference}
\end{table}

\begin{table*}[t]
\centering
\small
\begin{minipage}[t]{0.48\textwidth}
\centering
\color{suppadded}
\begin{tabular}{lr@{\enspace}lr@{\enspace}lr}
\toprule
Monkey C & Gain & Monkey M & Gain & Monkey T & Gain \\
\midrule
C-05 & 13.93 & M-03 & 15.64 & T-20 & 12.32 \\
C-06 & 15.34 & M-04 & 17.56 & T-21 & 21.34 \\
C-07 & 13.13 & M-05 & 33.87 & T-22 & 25.44 \\
C-08 & 6.83 & M-06 & 25.64 & T-23 & 29.47 \\
C-09 & 15.75 & M-07 & 6.79 & T-24 & 21.00 \\
C-10 & 13.03 & M-08 & 12.79 & T-25 & 25.48 \\
C-11 & 15.41 & M-09 & 18.02 & T-26 & 6.60 \\
C-12 & 27.79 & M-10 & 10.46 & & \\
& & M-11 & 53.95 & & \\
\bottomrule
\end{tabular}
\end{minipage}\hfill
\begin{minipage}[t]{0.45\textwidth}
\centering
\color{suppadded}
\begin{tabular}{lr@{\qquad}lr}
\toprule
\multicolumn{4}{c}{Monkey I} \\
Session & Gain & Session & Gain \\
\midrule
I-16 & 16.97 & I-28 & 18.79 \\
I-17 & 19.93 & I-29 & 17.67 \\
I-18 & 22.70 & I-30 & 11.39 \\
I-19 & 19.07 & I-31 & 22.08 \\
I-20 & 17.25 & I-32 & 59.85 \\
I-21 & 10.45 & I-33 & 6.54 \\
I-22 & 10.36 & I-34 & 16.48 \\
I-23 & 15.66 & I-35 & 20.00 \\
I-24 & 19.19 & I-36 & 22.52 \\
I-25 & 13.07 & I-37 & 15.11 \\
I-26 & 18.11 & I-03 & 28.17 \\
I-27 & 26.78 & & \\
\bottomrule
\end{tabular}
\end{minipage}
\captionsetup{font=suppadded}
\caption{Paired velocity gains (Neural BAT minus
neural-only, in \(R^2\times100\) points) averaged over the four matched
seeds in each of the 47 held-out sessions. Read down each pair of
columns. I-03 is the last recording chronologically.}
\label{tab:supp_heldout_session_effects}
\end{table*}

The gain was positive in all 47 held-out sessions
(Table~\ref{tab:supp_heldout_session_effects}). All four animal-wise
means remained significant after correction (\(p<0.014\) in the
primary analysis); the mean conclusions also held at lags 0--3.
Among the slope tests, only C's all-session slope passed correction
(\(+4.621\) points per 10 days, 95\% CI \([1.702,7.541]\), adjusted
\(p=0.0438\)). We treat the other slope estimates as descriptive trends.
The stars in main-paper Fig.~3 summarize seed-wise tests; the analysis
here estimates the effect across recording sessions within each animal.
\end{suppaddition}

\section{Detailed Ablation Study}
\label{sec:detailed_ablation}

\begin{table*}[t!]
\centering
\small
\setlength{\tabcolsep}{5pt}
\begin{tabular}{l l c c}
\toprule
Ablation target & Variant & Held-in Session & Held-out Session \\
\midrule
\multirow{4}{*}{Trial-state input}
& Neural-only & 91.60$\pm$0.36 & 51.40$\pm$4.04 \\
& Neural + dynamic & 92.19$\pm$0.20 & 48.56$\pm$7.45 \\
& Neural + static & 91.58$\pm$0.34 & 61.94$\pm$3.13 \\
& Neural BAT & \textbf{92.42$\pm$0.14}
& \textbf{66.55$\pm$2.06} \\
\midrule
\multirow{3}{*}{Encoding and training}
& Direct trial-map conditioning
& 90.52$\pm$0.59 & 56.28$\pm$1.48 \\
& End-to-end Neural BAT & 90.46$\pm$0.82 & 65.21$\pm$5.07 \\
& Neural BAT & \textbf{92.42$\pm$0.14}
& \textbf{66.55$\pm$2.06} \\
\midrule
\multirow{3}{*}{Conditioning path}
& Query conditioning only
& 92.42$\pm$0.16 & 63.59$\pm$0.56 \\
& MLP fusion only
& \textbf{92.97$\pm$0.24} & 60.61$\pm$1.52 \\
& Neural BAT
& 92.42$\pm$0.14 & \textbf{66.55$\pm$2.06} \\
\bottomrule
\end{tabular}
\caption{Detailed ablation study on the center-out (CO) task of Monkey C. Values are velocity decoding
$R^2\times100$ (mean$\pm$s.d. over four seeds). The Neural BAT configuration used in the main text is repeated
within each group for reference.}
\label{tab:detailed_ablation}
\end{table*}

\begin{table*}[t!]
\centering
\small
\setlength{\tabcolsep}{6pt}
\begin{tabular}{lcc}
\toprule
Variant & Velocity & Position \\
\midrule
Neural-only & 90.05$\pm$0.16 & 93.68$\pm$0.05 \\
Neural + dynamic & 90.12$\pm$0.24 & 96.75$\pm$0.05 \\
Neural + static & 91.22$\pm$0.27 & 97.97$\pm$0.10 \\
End-to-end Neural BAT & 90.88$\pm$0.29 & 98.05$\pm$0.07 \\
Neural BAT & 91.20$\pm$0.21 & 98.01$\pm$0.01 \\
Direct trial-map conditioning & \textbf{91.37$\pm$0.24}
& \textbf{98.15$\pm$0.03} \\
\bottomrule
\end{tabular}
\caption{Trial-state encoding on the obstacle-constrained MAZE task (Monkey Je). Velocity and position
results are reported as $R^2\times100$ (mean$\pm$s.d. over four seeds).}
\label{tab:maze_encoding_ablation}
\end{table*}

This section tests three central claims: whether static task geometry and
causal movement history provide complementary information, whether the
spatial semantics of a trial map can be compressed into a compact effective
state, and whether the two conditioning pathways jointly produce
cross-session gains. The relatively regular task geometry of Monkey C's CO
task isolates the stabilizing effect of task state under neural drift
(Table~\ref{tab:detailed_ablation}). The MAZE task of Monkey Je contains
obstacle constraints and trial-varying spatial layouts, further testing
whether BAT preserves more complex spatial relationships
(Table~\ref{tab:maze_encoding_ablation}). Cross-session results on Monkeys C
and M follow the same held-in/held-out protocol as the main paper, and all
results are reported over four seeds.

\textbf{Static task geometry provides a stable anchor, while causal history
provides complementary updates.}
On Monkey C, Neural + static increases held-out velocity from 51.40 for
Neural-only to 61.94, while Neural BAT, which combines static geometry and
dynamic feedback, further reaches 66.55. Neural + dynamic alone does not
provide an equally stable anchor, showing that the gain is not explained by
additional history alone; dynamic feedback benefits from task geometry with
consistent physical meaning across sessions. On the obstacle-constrained
MAZE task, Neural + dynamic and Neural + static raise position decoding from
93.68 to 96.75 and 97.97, respectively, and the full Neural BAT reaches
98.01. The same design increases held-out velocity and position on Monkey
M's CO task from \(36.15\pm5.42\) and \(58.80\pm4.07\) to
\(57.78\pm2.50\) and \(76.82\pm2.74\), respectively.
\textbf{These ablations establish static geometry as the primary semantic
anchor connecting neural evidence across sessions, with causal movement
history updating the current trial phase relative to that anchor. Their
combination applies to both regular CO geometry and complex
obstacle-constrained MAZE layouts.}

\textbf{Two-stage training compresses dense spatial semantics into a compact
state.}
Direct trial-map conditioning raises Monkey C held-out velocity from 51.40
to 56.28, confirming that the trial map itself carries useful cross-session
spatial semantics. Encoding these semantics into a recurrent trial state
allows Neural BAT to reach 66.55, compared with 65.21 for End-to-end Neural
BAT, while reducing the standard deviation across seeds from 5.07 to 2.06.
Independent trial-map pretraining therefore provides more stable
cross-session conditioning. On the more complex MAZE task, the
226,864-parameter Neural BAT reaches velocity and position scores of 91.20
and 98.01, closely matching the 91.37 and 98.15 achieved by Direct trial-map
conditioning with 5.85M parameters---approximately \(25.8\times\) the model
size of Neural BAT.
\textbf{These ablations establish that two-stage BAT Encoder training
preserves key spatial semantics, including obstacle constraints, and
converts a dense trial map into a compact, stable decoding condition.}

\textbf{Dual-path conditioning jointly converts task state into decoding
gains.}
On Monkey C, Query conditioning only and MLP fusion only achieve held-out
velocity scores of 63.59 and 60.61, respectively, both above the Neural-only
score of 51.40. Combining both pathways in Neural BAT further raises the
score to 66.55. Query conditioning uses task state to select currently
relevant neural evidence, while MLP fusion preserves this condition through
subsequent feature transformations.
\textbf{These ablations establish that the cross-session advantage of
Neural BAT arises from the complementary interaction between evidence
selection and feature fusion rather than from a single shortcut.}

\begin{suppaddition}
\subsection{\suppedit{Decoding Accuracy and Computational Efficiency of Task Conditioning}}
\label{sec:supp_matched_conditioning}

\suppedit{We compared three conditioning methods on 17 held-out
center-out (CO) sessions from Monkeys C and M. Each decoder used
the same targets and its own last 36 position predictions
(\(144\,\mathrm{ms}\)). Within each animal, we matched training schedules,
data splits and validation-based checkpoint selection.}
The neural-only control received no task inputs.
Raw concatenation adds a linear projection of task inputs to the
neural drive before spiking. Feature-wise linear modulation (FiLM)
predicts a scale and offset for each feature of that drive. Both
controls use raw inputs without a pretrained BAT Encoder.

\begin{table*}[t]
\centering
\small
\setlength{\tabcolsep}{4pt}
\color{suppadded}
\begin{tabular*}{0.96\textwidth}{@{\extracolsep{\fill}}lrrrrrrr@{}}
\toprule
& \multicolumn{2}{c}{Monkey C} & \multicolumn{2}{c}{Monkey M}
& \multicolumn{3}{c}{Dense operations per step} \\
\cmidrule(lr){2-3}\cmidrule(lr){4-5}\cmidrule(lr){6-8}
Method & Velocity & Position & Velocity & Position & MACs & ACs & Weighted cost \\
\midrule
Neural-only & 51.39 & 44.03 & 36.15 & 58.80 & 0 & 148,352 & 148,352 \\
Raw concatenation & 65.16 & 72.47 & 60.09 & 77.60 & 18,432 & 148,352 & 240,512 \\
Raw FiLM & 64.66 & 73.27 & \textbf{61.94} & \textbf{80.17} & 51,200 & 148,352 & 404,352 \\
Neural BAT & \textbf{66.55} & \textbf{75.12} & 57.79 & 76.82 & 13,869 & 191,360 & 260,704 \\
\bottomrule
\end{tabular*}
\captionsetup{font=suppadded}
\caption{\suppedit{Held-out CO decoding and synaptic computation.
Scores are unperturbed \(R^2\times100\), averaged across sessions and four
matched decoder seeds. Bold indicates the highest mean per output and animal.}
Dense counts assume no zero skipping in the folded models and
amortize static encoding over each trial. The illustrative cost
\(\mathrm{ACs}+5\,\mathrm{MACs}\) is computed before rounding, assuming
that one multiply--accumulate (MAC) costs five accumulations (ACs).
It excludes memory access, neuron updates and elementwise modulation.
\suppedit{This table and Table~\ref{tab:supp_target_robustness}
use unrounded scores. Relative to the four-decimal logs used in
Tables~\ref{tab:supp_cross_session_heldout} and~\ref{tab:detailed_ablation},
mean velocity differs by 0.01 point for neural-only on C and Neural BAT on M.}}
\label{tab:supp_matched_conditioning}
\end{table*}

\suppedit{\textbf{Accuracy--computation trade-off.}
Neural BAT improved velocity and position decoding over the neural-only
control on both animals (Table~\ref{tab:supp_matched_conditioning}).
On Monkey C, it achieved the highest mean scores for both outputs.
Velocity and position \(R^2\times100\) increased by 1.39 and 2.65 points
over concatenation and by 1.89 and 1.85 points over FiLM, respectively.}
Neural BAT used the fewest dense MACs per step among the three
task-conditioned decoders, 24.8\% fewer than concatenation and 72.9\%
fewer than FiLM. At five ACs per MAC, its weighted dense synaptic cost
was 35.5\% lower than FiLM's.

\textbf{Efficient task-state conditioning.}
The BAT Encoder separates static task geometry from dynamic feedback.
It caches the \(72\times192\) target projection once per CO trial.
Every \(4\,\mathrm{ms}\), it projects the 36 most recent two-dimensional
positions through a \(72\times192\) matrix and combines the result with
the cached representation to form spiking queries. These queries select
neural evidence through cross-attention. Concatenation applies a
\(144\times128\) projection to the combined inputs at every step.
FiLM adds a \(128\times256\) projection to generate per-feature scales
and offsets.
\end{suppaddition}

\begin{suppaddition}
\section{Robustness to Errors in Task Inputs and Position Feedback}
\label{sec:supp_input_feedback_robustness}

We perturbed the two inputs to the BAT Encoder separately. For static
target geometry, we tested whether decoding gains persist with noisy,
missing, or delayed targets. For dynamic feedback, we examined how
errors in predicted positions propagate into subsequent estimates.

\subsection{Target Noise, Missing Targets, and Target Delay}
\label{sec:supp_target_robustness}

We froze the four-seed checkpoints and replayed complete held-out
CO trials from C-05--12 and M-03--11. The archived supplementary
protocol used a 36-step position history (\(144\,\mathrm{ms}\)),
session-level normalization and target-coordinate calibration.
We varied one property of the presented target at a time: a fixed
two-dimensional Gaussian shift within a trial (axis-specific standard
deviations of 5, 10, or 20\% of training-position standard deviations),
target-channel masking in 25, 50, 75, or 100\% of trials, or a delay
of 1, 2, 4, or 8 bins (4, 8, 16, or 32 ms). We used three perturbation seeds for stochastic
conditions and one repeat for deterministic conditions. Until the
delayed target appeared, the target channel was zero; when it arrived,
the static state was updated without resetting position history.
Neural inputs, trial boundaries, and scoring labels were identical
across paired conditions. Each run used its own past predictions.

\begin{table*}[t]
\centering
\small
\color{suppchanged}
\begin{tabular*}{0.94\textwidth}{@{\extracolsep{\fill}}llrrrr@{}}
\toprule
& & \multicolumn{2}{c}{Monkey C} & \multicolumn{2}{c}{Monkey M} \\
\cmidrule(lr){3-4}\cmidrule(lr){5-6}
Condition & Setting & Velocity & Position & Velocity & Position \\
\midrule
Neural-only & No task input & 51.39 & 44.03 & 36.15 & 58.80 \\
Neural BAT & No perturbation & 66.55 & 75.12 & 57.79 & 76.82 \\
\midrule
Target noise & 5\% & 66.43 & 74.97 & 57.82 & 76.87 \\
& 10\% & 66.42 & 74.91 & 57.83 & 76.82 \\
& 20\% & 66.23 & 74.55 & 57.65 & 76.56 \\
\midrule
Target masking & 25\% & 61.56 & 67.39 & 55.19 & 70.50 \\
& 50\% & 55.93 & 58.91 & 52.86 & 64.56 \\
& 75\% & 50.47 & 50.37 & 50.48 & 58.70 \\
& 100\% & 44.87 & 41.88 & 48.01 & 52.38 \\
\midrule
Target delay & 4 ms & 66.38 & 74.91 & 57.90 & 76.95 \\
& 8 ms & 66.39 & 74.99 & 57.91 & 76.95 \\
& 16 ms & 66.39 & 74.98 & 57.94 & 76.90 \\
& 32 ms & 66.31 & 74.92 & 58.09 & 76.88 \\
\bottomrule
\end{tabular*}
\captionsetup{font=suppadded}
\caption{\suppedit{Held-out \(R^2\times100\) for all 11 target perturbations
applied to frozen Neural BAT. The reference rows match Table~\ref{tab:supp_matched_conditioning}.}
Noise is expressed relative to the training-position standard deviation
on each axis. Masking specifies the probability of withholding the target
for an entire trial. Values are averaged over perturbation repeats,
sessions and four training seeds.}
\label{tab:supp_target_robustness}
\end{table*}

\textbf{Robustness to imperfect target information.}
\suppedit{On both animals, velocity and position \(R^2\times100\)
stayed within 0.60 points of unperturbed scores under 5--20\% target
noise and within 0.31 points under 4--32 ms delays
(Table~\ref{tab:supp_target_robustness}). At 25\% and 50\% target
masking, Neural BAT outperformed neural-only decoding for both outputs
on both animals. At 50\% masking, gains across the full test set ranged
from 4.5 to 16.7 points.}

\subsection{Position Decoding after Sustained Feedback Bias}
\label{sec:supp_position_robustness}

\suppedit{We compared Neural BAT and raw concatenation on 17 held-out
CO sessions (1,682 trials on C and 1,837 on M) using the same decoder
training schedule and four matched seeds. Starting halfway through
each trial, we added a constant offset for 100 or 200 ms to each
predicted position entering the 36-step history.} For each duration,
we applied offsets in all four signed coordinate directions at 5, 10,
and 20\% of the root mean square of the two training-position
coordinate standard deviations. After offset removal, both models
retained their histories and recurrent states and continued to feed
back their own predictions. Neural inputs, targets, and scoring labels
were identical across paired runs.

\textbf{Position error relative to ground truth.}
For each model, we computed position mean squared error (MSE) against
the recorded trajectory over the first 200 ms after bias removal and
over the same interval in the unperturbed run. Their difference,
\[
  \Delta\mathrm{MSE} =
  \mathrm{MSE}_{\mathrm{perturbed}} - \mathrm{MSE}_{\mathrm{clean}},
\]
\suppedit{is the excess position MSE relative to each model's own
baseline (prespecified secondary measure).}

\textbf{Persistence of trajectory deviations.}
The prespecified primary measure, normalized residual, tracks how far
the perturbed prediction remains from the same model's unperturbed
prediction. We averaged the Euclidean distance between these predictions
150--200 ms after bias removal and divided by the offset magnitude.
This window begins after the last directly perturbed position has left
the 144-ms history.

For both measures, we averaged the four directions and four seeds
within each trial, then averaged trials within sessions and weighted
sessions equally. For the prespecified 10\% bias lasting 200 ms, we
estimated 95\% confidence intervals for the paired differences by
resampling sessions and trials within sessions.

\begin{table*}[!t]
\centering
\small
\color{suppadded}
\setlength{\tabcolsep}{3pt}
\begin{tabular*}{\textwidth}{@{\extracolsep{\fill}}rlrrrrrrrr@{}}
\toprule
& & \multicolumn{4}{c}{Excess position MSE (0--200 ms)}
& \multicolumn{4}{c}{Normalized residual (150--200 ms)} \\
\cmidrule(lr){3-6}\cmidrule(lr){7-10}
& & \multicolumn{2}{c}{Monkey C} & \multicolumn{2}{c}{Monkey M}
& \multicolumn{2}{c}{Monkey C} & \multicolumn{2}{c}{Monkey M} \\
\cmidrule(lr){3-4}\cmidrule(lr){5-6}\cmidrule(lr){7-8}\cmidrule(lr){9-10}
Duration & Bias & BAT & Concat. & BAT & Concat. & BAT & Concat. & BAT & Concat. \\
\midrule
200 ms & 5\% & 0.000037 & 0.000068 & 0.000420 & 0.017865 & 1.735 & 1.718 & 1.756 & 1.365 \\
& 10\%\(^{*}\) & 0.000104 & 0.000337 & 0.005287 & 0.069826 & 1.008 & 1.365 & 0.952 & 0.908 \\
& 20\% & 0.000266 & 0.001392 & 0.052180 & 0.286103 & 0.693 & 1.247 & 0.592 & 0.744 \\
\midrule
100 ms & 5\% & 0.000032 & 0.000014 & \(-0.001380\) & 0.003000 & 1.485 & 1.298 & 1.586 & 1.200 \\
& 10\% & 0.000060 & 0.000096 & 0.000282 & 0.020260 & 0.811 & 0.902 & 0.841 & 0.718 \\
& 20\% & 0.000115 & 0.000409 & 0.025915 & 0.090872 & 0.499 & 0.751 & 0.486 & 0.520 \\
\bottomrule
\end{tabular*}\par
\smallskip
\begin{tabular*}{\textwidth}{@{\extracolsep{\fill}}lcc@{}}
\toprule
BAT minus concat. (95\% CI), 200 ms, 10\% & Monkey C & Monkey M \\
\midrule
Excess position MSE (secondary) & \(-0.000233\;[-0.000392,-0.000048]\)
& \(-0.06454\;[-0.08878,-0.04245]\) \\
Normalized residual (primary) & \(-0.357\;[-0.476,-0.250]\)
& \(+0.043\;[-0.011,0.092]\) \\
\bottomrule
\end{tabular*}
\captionsetup{font=suppadded}
\caption{Position decoding after removal of feedback biases lasting
100 or 200 ms. Excess position MSE is the change in error against ground
truth over 0--200 ms, in squared position units. Negative values indicate
lower error than in the same model's clean run. The normalized residual
measures deviation from the clean prediction over 150--200 ms.
The lower panel reports paired differences (BAT minus concatenation)
and 95\% confidence intervals for the prespecified condition
(\(^{*}\)), computed before rounding.}
\label{tab:supp_position_robustness}
\end{table*}

\suppedit{\textbf{Robustness to sustained feedback errors.}
Neural BAT had lower mean excess position MSE than concatenation in
11 of 12 comparisons, including all six with a 200-ms bias
(Table~\ref{tab:supp_position_robustness}).}

At the largest tested bias (20\%), Neural BAT reduced mean excess
position MSE by approximately 71--82\% relative to concatenation
across both animals and both durations.
\suppedit{After the biased positions left the 144-ms history, Neural BAT
also had smaller normalized residuals in all four cases, indicating less
persistent deviation from its clean trajectory.}

\suppedit{At the prespecified 10\% bias lasting 200 ms, Neural BAT
reduced excess MSE by 69\% on C and 92\% on M relative to
concatenation. Both paired 95\% confidence intervals for the
differences lay below zero. The normalized residual was also smaller
on C, while the paired interval on M included zero.}
\end{suppaddition}

\section{Discussion}

This study demonstrates that cross-session robustness need not arise solely
from neural representations. Existing approaches primarily mitigate shifts
in neural distributions through cross-day alignment, domain adaptation, or
multi-session pretraining. Neural BAT instead organizes task geometry and
causal trajectory feedback into a trial state with stable physical semantics
and continuously uses this state to condition neural evidence. Results across
four datasets, six subjects, and three motor tasks show that a recursively
updated task state can directly participate in time-step-wise kinematic
inference, improving both single-session accuracy and held-out-session
robustness.

These gains do not assume that neural activity ceases to drift. When task
state is not explicitly observed, similar neural patterns across sessions may
correspond to different goals, environmental constraints, or trial phases,
forcing a neural-only mapping to resolve session-dependent mixing between
neural evidence and task state. BAT reduces this implicit inference burden
through a shared task coordinate system. The input ablation supports this
interpretation: static task geometry raises Monkey C's held-out velocity
score from 51.40 to 61.94, dynamic feedback further increases it to 66.55,
whereas the task-state-only control reaches 19.08 in
\(R^2\times100\). Thus, static geometry provides a cross-session semantic
anchor, while dynamic feedback updates trial progress within this coordinate
system; together they condition, rather than replace, the neural evidence.

The conditioning-path ablation further identifies the feedback-conditioned
query as the primary route of improvement. Query-only conditioning raises
held-out performance to 63.59, accounting for approximately 80\% of the full
model's gain over the neural-only baseline and supporting the core design of
using task state to guide neural-evidence aggregation. MLP-only fusion reaches
60.61, while adding MLP fusion to the Query pathway brings the complete model
to 66.55. Task-state-guided evidence aggregation therefore constitutes the
principal mechanism, with MLP fusion further preserving and reinforcing the
task condition.

The two-stage training of Neural BAT turns task state into a compact,
reusable semantic interface. Trial-map reconstruction first trains the
encoder to preserve obstacles, targets, and causal movement history without
relying on neural activity. The BAT Encoder is then frozen, allowing the
neural decoder to learn its conditional mapping within a fixed state space.
On Monkey C, Neural BAT raises the mean held-out velocity score from
56.28 with direct trial-map conditioning to 66.55
(Table~\ref{tab:detailed_ablation}). Relative to end-to-end training,
independent BAT Encoder pretraining increases the mean score from 65.21
to 66.55 and reduces the standard deviation across four seeds by 59.4\%
(from 5.07 to 2.06). On the MAZE task, compact Neural BAT attains
comparable decoding performance with
far fewer parameters than dense conditioning, indicating that it retains the
spatial structure most useful for decoding.

The cross-model plug-in results establish that the BAT Encoder is not tied to
a particular SNN architecture, but can serve as a general task-state
conditioning interface. After integration with RAT SNN, AEGRU, bigRSNN, and
Spikachu, all eight backbone--subject combinations achieve a higher held-out
mean than both their corresponding Base and training-matched Control, with
gains of \(1.28\)--\(21.48\) \(R^2\times100\) points over Base. BAT further
improves RAT SNN after neural-data pretraining, showing that task-side
semantic anchoring complements neural-side representation learning. BAT is
therefore both the state module of Neural BAT and a lightweight interface
that transfers across ANN and SNN decoders while remaining compatible with
neural pretraining.

\suppedit{Neural BAT outperforms its neural-only control at every tested
scale on held-out sessions. Even the model with approximately 20k
parameters surpasses larger neural-only variants. In the main paper's
NeuroBench comparison, the 227k model uses
fewer effective ACs than bigRSNN, RAT SNN and Spikachu, and fewer
effective MACs than AEGRU and Spikachu.}
\textcolor{suppadded}{Separating static task geometry from dynamic
feedback lets Neural BAT reuse the target projection across a CO trial.
It requires the fewest dense MACs per step among the three decoders
with matched task inputs
(Table~\ref{tab:supp_matched_conditioning}).}
\suppedit{This reduction in multiplications and the single-path
deployment graph obtained through structural reparameterization make
Neural BAT attractive for resource-constrained implantable systems.}

Our experiments focus on motor-decoding settings in which task geometry can
be explicitly provided by the experimental system, whereas practical iBMIs
may operate in dynamic environments that cannot be fully specified in
advance. In such settings, a pretrained visual-semantic extraction or scene
understanding module could serve as an upstream perception component. It
could extract targets, actionable objects, and spatial constraints from
current and historical camera observations and transform them into the
causal task state required by BAT. The visual module would acquire
environmental semantics, while the BAT Encoder would combine them with
behavioral feedback into a compact state that conditions high-frequency
neural decoding. Because environmental semantics need not be re-estimated in
every neural time bin, and Neural BAT does not rely exclusively on these
semantics, the visual state could be updated at a lower frequency while the
decoder maintains causal inference at every time step.

\subsection{Limitations and Future Directions}

Evaluating this perception-to-task-state extension in an online closed-loop
system with visual input is an important next step, particularly for
characterizing how visual errors, state uncertainty, and feedback latency
affect recurrent decoding. The current results are derived primarily from
offline nonhuman-primate data; long-term online control and deployment on
physical hardware will further establish the practical scope of the method.
BAT could also be combined with neural alignment or large-scale neural
pretraining, allowing task-side semantic anchoring and neural-side
distribution stabilization to address complementary sources of cross-session
variation. This combination provides a natural path toward dynamic targets,
complex three-dimensional environments, and long-term implantable
applications.

Overall, Neural BAT advances continuous motor decoding from neural-only
prediction to task-state-conditioned inference. Its central contribution is
to organize session-varying neural evidence through a compact, causal state
with stable physical semantics, thereby combining accuracy, cross-session
robustness, architectural transferability, and computational efficiency.

\bibliography{aaai2027}